\documentclass[11pt,letterpaper]{article}
\usepackage[T1]{fontenc}
\usepackage{mathptmx}
\usepackage[letterpaper,textwidth=6.75in,top=0.85in,bottom=0.85in]{geometry}
\usepackage{microtype}
\usepackage{xcolor}
\usepackage{graphicx,amsmath,amssymb,booktabs,multirow}
\usepackage[numbers,sort&compress]{natbib}
\usepackage[font=small,labelfont=bf,labelsep=period]{caption}
\usepackage[section]{placeins}
\usepackage{colortbl}
\usepackage{tabularx}
\usepackage[listings,breakable,skins]{tcolorbox}
\definecolor{promptheader}{HTML}{ECECEC}
\definecolor{promptbody}{HTML}{FAFAFA}
\definecolor{promptborder}{HTML}{B8B8B8}
\definecolor{promptink}{HTML}{202020}
\newtcblisting{suppprompt}[2][10]{
  enhanced,breakable,listing only,
  title={#2},fonttitle=\bfseries\normalsize,coltitle=promptink,
  colbacktitle=promptheader,colback=promptbody,colframe=promptborder,
  boxrule=0.5pt,arc=2pt,outer arc=2pt,
  left=7pt,right=7pt,top=6pt,bottom=6pt,
  toptitle=4pt,bottomtitle=4pt,
  before skip=6pt,after skip=7pt,
  listing options={
    basicstyle=\fontencoding{T1}\fontfamily{lmtt}\fontsize{8.5}{#1}\selectfont\color{promptink},
    columns=fullflexible,keepspaces=true,showstringspaces=false,
    breaklines=true,breakatwhitespace=true,breakindent=0pt,
    aboveskip=0pt,belowskip=0pt,upquote=true,tabsize=2,
    keywordstyle={},commentstyle={},stringstyle={},
    literate={-}{{\char45}}1
  }
}
\newcolumntype{R}{>{\raggedleft\arraybackslash}X}

\definecolor{suppoverall}{HTML}{ECE7F4}
\definecolor{suppgeometry}{HTML}{E6EDF7}
\definecolor{suppsemantic}{HTML}{E5F0EB}
\definecolor{suppappearance}{HTML}{F3ECDF}
\definecolor{suppheader}{HTML}{EEEEEE}
\definecolor{suppneutral}{HTML}{FAFAFA}
\definecolor{suppcomplete}{HTML}{E6EDF7}
\definecolor{suppincomplete}{HTML}{F6DFC9}
\usepackage[hyphens]{url}
\definecolor{reportlink}{RGB}{33,73,110}
\usepackage[colorlinks,allcolors=reportlink,bookmarksnumbered]{hyperref}
\hypersetup{pdfauthor={Wanshui Gan, Jinghao Yan, Kaixu Chen, Xinyu Lian, Qiao Yu, Junjie Liu, Jinlong Jiang, Yingxiang Xu, Xueyuan Wei, Yixuan Yang, Xudong Xu, Peizhou Cao, Tao Lu, Linna Yin, Zhaoyang Lyu, Tianfan Xue, Bin Zhao, Chunhua Shen, Weinan Zhang}}
\hypersetup{pdftitle={Spatial Coding First Exam: Evaluating Native Spatial Coding of VLMs in Metric Space},
  pdfsubject={Technical Report}}
\newenvironment{strip}{\par\noindent\begin{minipage}{\linewidth}}{\end{minipage}\par}

\begin{document}
\noindent\includegraphics[width=1.7in]{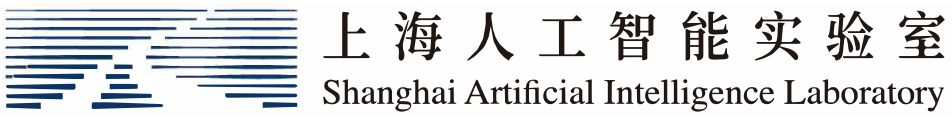}%
  \hfill\raisebox{4pt}{\href{https://ganwanshui.github.io/Spatial-Coding-First-Exam/}{\textbf{Project page}}}%
\par
\smallskip
\hrule
\begin{center}
  {\LARGE\bfseries Spatial Coding First Exam:\par}
  \smallskip
  {\LARGE\bfseries Evaluating Native Spatial Coding of VLMs in Metric Space\par}
  \medskip
  {\large
    Wanshui Gan\textsuperscript{*\textdagger}, Jinghao Yan\textsuperscript{*}, Kaixu Chen\textsuperscript{*}, Xinyu Lian\textsuperscript{*}, Qiao Yu\textsuperscript{*},\\
    Junjie Liu, Jinlong Jiang, Yingxiang Xu, Xueyuan Wei, Yixuan Yang, Xudong Xu, Peizhou Cao,\\
    Tao Lu, Linna Yin, Zhaoyang Lyu\textsuperscript{\textdaggerdbl}, Tianfan Xue, Bin Zhao, Chunhua Shen, Weinan Zhang\par}
  \smallskip
  {\small
    \textsuperscript{*}Core Contributor\qquad
    \textsuperscript{\textdagger}Project Lead\qquad
    \textsuperscript{\textdaggerdbl}Corresponding Author\par}
\end{center}
\begin{strip}
  \centering
  \includegraphics[width=\textwidth]{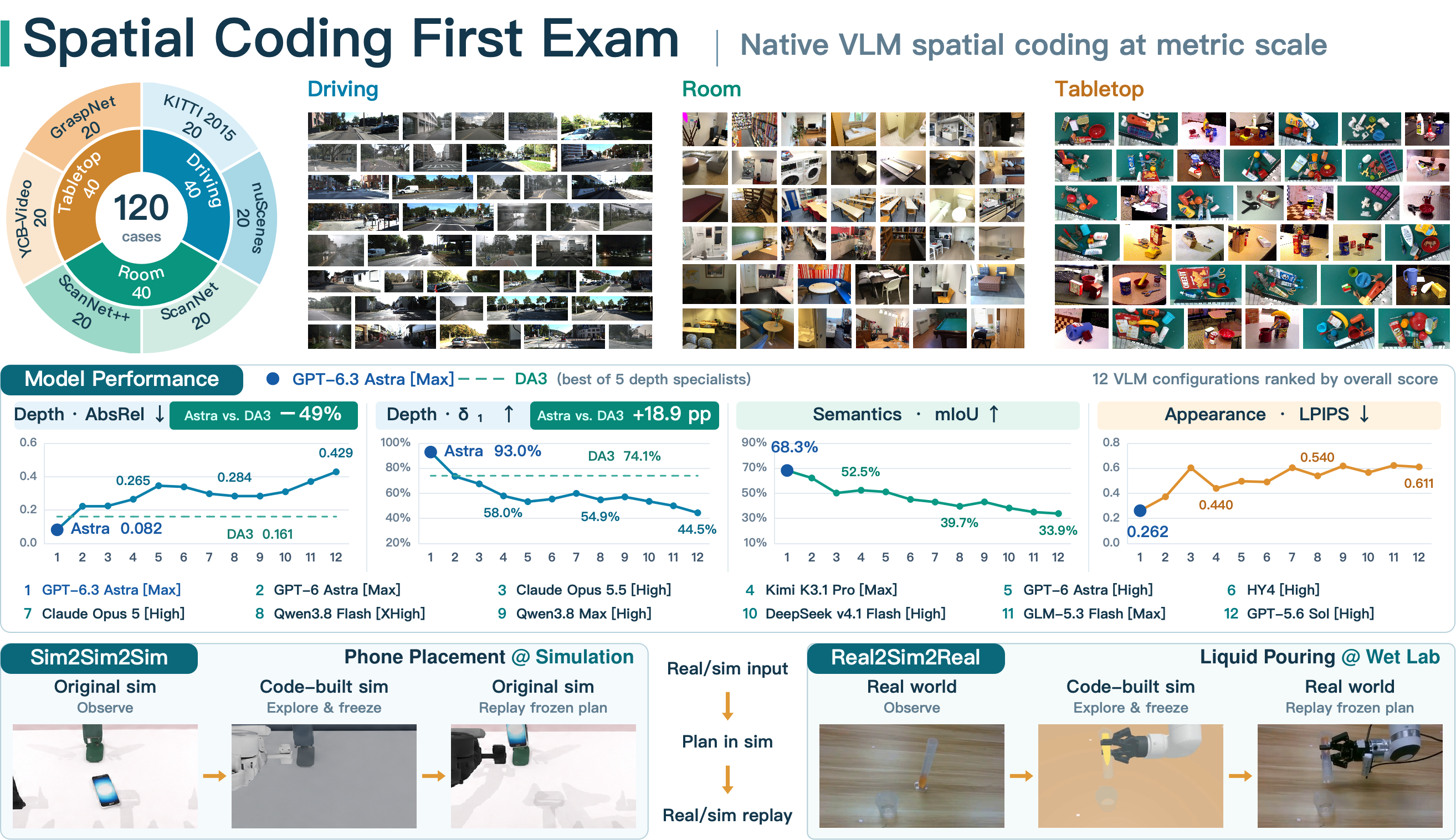}%
  \captionsetup{hypcap=false}
  \captionof{figure}{\textbf{Spatial Coding First Exam.}
    The benchmark spans 120 real scenes from six datasets (40 each for driving, indoor, and tabletop settings).
    GPT-6.3 Astra [Max] (blue dots) ranks first among 12 VLM configurations in overall reconstruction score (79.51).
    It is the only VLM tested to surpass Depth Anything 3 (DA3, dashed lines), the strongest of five depth specialists, on both macro-average AbsRel and $\delta_1$.
    Phone placement in simulation (Sim2Sim2Sim) and liquid pouring in a wet-lab setup (Real2Sim2Real) illustrate how spatial coding supports robotic manipulation.%
  }
  \label{fig:teaser}
  \captionsetup{hypcap=true}
\end{strip}
\medskip
\begin{abstract}
We introduce Spatial Coding First Exam, a benchmark for evaluating the native spatial coding capabilities of vision-language models (VLMs) in metric space. The benchmark assesses the ability of VLMs to reconstruct real-world scenes as executable 3D programs across driving, indoor, and tabletop environments, jointly evaluating geometric, semantic, and visual fidelity. Our results show that GPT-6.3 Astra, given a single uncalibrated RGB image, outperforms all five evaluated dedicated depth models in both macro-average AbsRel and $\delta_1$ across six datasets. To establish the practical relevance of spatial coding, we further conduct Sim2Sim2Sim and Real2Sim2Real experiments. Across all three simulated domains, depth-assisted reconstruction reduces mean geometric errors and improves aggregate downstream task success rates compared with RGB-only reconstruction. Real2Sim2Real further demonstrates that trajectories planned in reconstructed scenes can be successfully transferred to physical robotic manipulation tasks. These findings highlight the importance of metric-scale spatial coding for spatial understanding and embodied intelligence.
\end{abstract}
\clearpage

\section{Introduction}
\label{sec:intro}
\begin{table*}[t]
  \centering
  \caption{\textbf{Comparison of 3D Scene Coding Benchmarks.} Spatial Coding First Exam is designed to evaluate the practical 3D scene coding capabilities of VLMs, providing a comprehensive assessment across three scene categories under realistic settings.}
  \label{tab:benchmark_comparison}
  \begingroup
  \footnotesize
  \setlength{\tabcolsep}{3pt}
  \renewcommand{\arraystretch}{1.2}
  \begin{tabular*}{\textwidth}{@{\extracolsep{\fill}}l*{7}{c}r@{}}
    \toprule
    \multirow{2}{*}{Method} & \multicolumn{4}{c}{Evaluation characteristics} & \multicolumn{3}{c}{Scene coverage} & \multirow{2}{*}{\shortstack{Evaluation samples\\(real / total)$^{\dagger}$}} \\
    \cmidrule(lr){2-5}\cmidrule(lr){6-8}
    & \shortstack{Real\\scene} & \shortstack{Native\\coding} & \shortstack{Metric\\space} & \shortstack{Real2Sim\\2Real} & Tabletop & Room & Driving & \\
    \midrule
  3DCodeBench (2026)~\cite{gao2026codebench} & $\times$ & $\checkmark$ & $\times$ & $\times$ & $\times$ & $\times$ & $\times$ & 0 / 212 \\
  3DCodeVerse (scene track, 2026)~\cite{gao2026codeverse} & $\times$ & $\checkmark$ & $\times$ & $\times$ & $\times$ & $\times$ & $\times$ & 0 / 50 \\
  Code-as-Room (2026)~\cite{yang2026codeasroom} & $\times$ & $\checkmark$ & $\times$ & $\times$ & $\times$ & $\checkmark$ & $\times$ & 0 / 41 \\
  VIGA (BlenderBench) (2026)~\cite{yin2026viga} & $\times$ & $\checkmark$ & $\times$ & $\times$ & $\checkmark$ & $\checkmark$ & $\times$ & 0 / 27 \\
  BlenderWorld (2026)~\cite{fang2026blenderworld} & $\checkmark$ & $\times$ & $\times$ & $\times$ & $\checkmark$ & $\checkmark$ & $\checkmark$ & $\leq$145 / 223 \\
  AWSM (2026)~\cite{awsm_2026} & $\times$ & $\checkmark$ & $\checkmark$  & $\times$ & $\times$ & $\checkmark$ & $\times$ & 0 / 1 \\
  REST3D (2026)~\cite{ma2026rest3d} & $\checkmark$ & $\times$ & $\times$ & $\times$ & $\checkmark$ & $\checkmark$ & $\times$ & $<$37 / 47 \\
  SceneConductor (2026)~\cite{kim2026sceneconductor} & $\checkmark$ & $\times$ & $\times$ & $\times$ & $\times$ & $\checkmark$ & $\times$ & 20 / 20 \\
  SimFoundry (2026)~\cite{ranawaka2026simfoundry} & $\checkmark$ & $\times$ & $\checkmark$ & $\checkmark$ & $\checkmark$ & $\times$ & $\times$ & 12 / 12 \\
  SceneRig (2026)~\cite{luo2026scenerig} & $\checkmark$ & $\times$ & $\checkmark$ & $\checkmark$ & $\checkmark$ & $\times$ & $\times$ & $<$33 / 80 \\
  ARSTAG (2026)~\cite{li2026arstag} & $\checkmark$ & $\times$ & $\checkmark$ & $\checkmark$ & $\checkmark$ & $\times$ & $\times$ & 12 / 12 \\
\midrule
  \textbf{Spatial Coding First Exam (ours)} & $\checkmark$ & $\checkmark$ & $\checkmark$ & $\checkmark$ & $\checkmark$ & $\checkmark$ & $\checkmark$ & \textbf{120 / 120} \\
    \bottomrule
  \end{tabular*}
  \par\smallskip
  \begin{minipage}{\textwidth}
    \footnotesize
    $^{\dagger}$Counts refer to real-camera inputs / total evaluation samples. 3DCodeBench counts object instances and 3DCodeVerse counts scene prompts. Of the 223 BlenderWorld tasks, 145 include image or video references, giving an upper bound on tasks with real-camera inputs. $\checkmark$ indicates that the published evaluation documents the criterion or scene type. $\times$ indicates that it is absent or unconfirmed. $<$ denotes a strict upper bound on the real-camera count.

    \smallskip
    \emph{Real scene}: inputs include photographs captured by real cameras. \emph{Native coding}: scene predictions originate from the VLM without auxiliary perception or 3D-generation models. \emph{Metric space}: reconstructed scenes retain absolute scale. \emph{Real2Sim2Real}: a scene is reconstructed from real observations, planning or policy learning takes place in that scene, and the resulting plan or policy is validated on a real robot. 
  \end{minipage}
  \endgroup
\end{table*}

\begin{quote}
\small\itshape
``What I cannot create, I do not understand.''\\
\hspace*{\fill}\upshape Richard Feynman~\cite{caltech1988feynman}
\end{quote}

Reconstructing real-world scenes as executable 3D programs requires models to jointly reason about geometry, semantics, appearance, and metric scale, providing a comprehensive evaluation of spatial understanding. Frontier vision-language models (VLMs) can generate code specifying scene geometry, semantics, positions, and orientations from visual observations~\cite{wang20263dcos,he2026thinking}. Existing approaches largely follow the inverse graphics paradigm, iteratively refining 3D scenes through a code-render-inspect loop~\cite{yin2026viga,huang2024blenderalchemy}, with promising applications in simulation and spatial reasoning~\cite{awsm_2026}. Despite emerging benchmarks for 3D generation~\cite{gao2026codebench,yang2026codeasroom}, native spatial coding in real-world metric space remains underexplored. We address this gap by introducing a benchmark that directly evaluates VLMs' ability to reconstruct metric-scale 3D scenes through executable code.

Table~\ref{tab:benchmark_comparison} summarizes the key distinctions between our benchmark and existing benchmarks. Our work is motivated by two considerations. First, we aim to evaluate VLMs' native spatial coding capabilities under practical conditions, using real-world observations without relying on auxiliary models for depth estimation (e.g., MoGe-2~\cite{wang2025moge2}), instance segmentation (e.g., SAM 3~\cite{carion2026sam3}), or 3D object generation (e.g., SAM 3D~\cite{sam3dteam2026sam3d}). We further emphasize metric-scale reconstruction to assess real-world geometric fidelity and support downstream Real2Sim2Real applications~\cite{villasevil2024reconciling,chen2024urdformer}. Second, comprehensive evaluation requires diverse scenes and observation settings. We therefore curate 120 real-world scenes from six datasets, spanning tabletop, indoor, and driving environments, with depth and semantic annotations. We consider four input configurations, including an uncalibrated single view, a calibrated single view, and calibrated three-view inputs with narrow or wide baselines.

Using this benchmark, we evaluate twelve VLM configurations under a unified evaluation harness, focusing on their native spatial coding capabilities. Given the limited observations available in practical scenarios, we assess reconstruction quality by comparing rendered depth, semantic maps, and RGB images against ground truth, providing complementary measures of geometric, semantic, and visual fidelity.

We further validate the practical utility of our benchmark through Sim2Sim2Sim experiments across autonomous driving, indoor navigation, and tabletop manipulation, as well as Real2Sim2Real experiments on real-world robotic manipulation. Both settings evaluate whether action plans developed in code-reconstructed environments can successfully transfer back to the original environments. Across all three simulated domains, depth-assisted reconstruction improves both average geometric accuracy and aggregate task success rates, highlighting the practical relevance of metric-scale spatial reconstruction for embodied applications.

In summary, we contribute the following:

\begin{enumerate}
  \item We introduce \textbf{Spatial Coding First Exam}, a benchmark for reconstructing metric-scale scenes as executable 3D programs, with \textbf{120 annotated real-world scenes} spanning tabletop, indoor, and driving environments.
  \item We evaluate \textbf{twelve VLM configurations} on \textbf{native spatial coding} without auxiliary models, measuring reconstruction quality across geometry, semantics, and appearance.
  \item We investigate the relationship between reconstruction quality and task success through \textbf{Sim2Sim2Sim and Real2Sim2Real experiments} in driving, navigation, and manipulation.
\end{enumerate}

\section{Related Work}
\label{sec:related_work}

\subsection{Programmatic 3D and 4D Reconstruction}

Code-based inverse graphics represents scenes as editable programs and uses visual feedback to guide reconstruction and editing~\cite{huang2024blenderalchemy,he2026thinking,wang20263dcos,awsm_2026}. Benchmarks now span object and room generation~\cite{gao2026codebench,yang2026codeasroom}, graphics editing in BlenderGym, BlenderBench, and 3DCodeEdit~\cite{gu2025blendergym,yin2026viga,wang20263dcodeedit}, and video-based reconstruction in 4DCodeBench and BVB~\cite{shen20264dcodebench,tang2026bvb}. This research focuses on reconstruction from single or sparse multi-view real images at absolute metric scale across tabletop, indoor, and driving scenes. Joint depth, semantic, and RGB evaluation retains scale and camera-estimation errors without reference-based alignment.

\subsection{Model-Assisted Scene Reconstruction}

Learned reconstruction methods recover dense geometry~\cite{wang2024dust3r,wang2025moge2,wang2025vggt} or structured scene descriptions~\cite{avetisyan2024scenescript} from visual observations. The data collection pipeline for MAGE~\cite{he2026mage} uses a vision-language agent to identify objects in a scene and retrieve their size distributions to recover metric scale from relative geometry. Scene-level pipelines combine specialized perception and object generation with layout reasoning to produce editable environments~\cite{ma2026rest3d,kim2026sceneconductor}. Our protocol isolates native VLM spatial coding: the evaluated model infers scene structure and scale through a shared Blender execution-and-rendering interface, without auxiliary perception models, 3D generators, or retrieved assets.

\subsection{Simulation-Ready Reconstruction for Action Transfer}

Real-to-sim pipelines construct interactive environments for policy learning and transfer~\cite{villasevil2024reconciling,chen2024urdformer}. Recent systems further automate scene creation, simulator integration, and task-specific demonstration generation~\cite{ranawaka2026simfoundry,luo2026scenerig,li2026arstag}. RoboSnap~\cite{zhang2026robosnap} reconstructs a scene from a single RGB image and uses it for trajectory replay and policy evaluation. Agentic Real2Sim~\cite{chen2026agenticreal2sim} uses vision-language agents to reconstruct robot interactions from recordings, producing physics simulations for policy fine-tuning and evaluation. We use action transfer to evaluate the utility of VLM-generated scene code. Actions selected in reconstructed environments are replayed in the source environment: Sim2Sim2Sim covers driving, indoor navigation, and tabletop manipulation, while Real2Sim2Real tests physical tabletop manipulation. This evaluation connects reconstruction quality to downstream task success.

\section{Spatial Coding First Exam}
\label{sec:method}
\begin{figure*}[t]
  \centering
  \includegraphics[width=\textwidth]{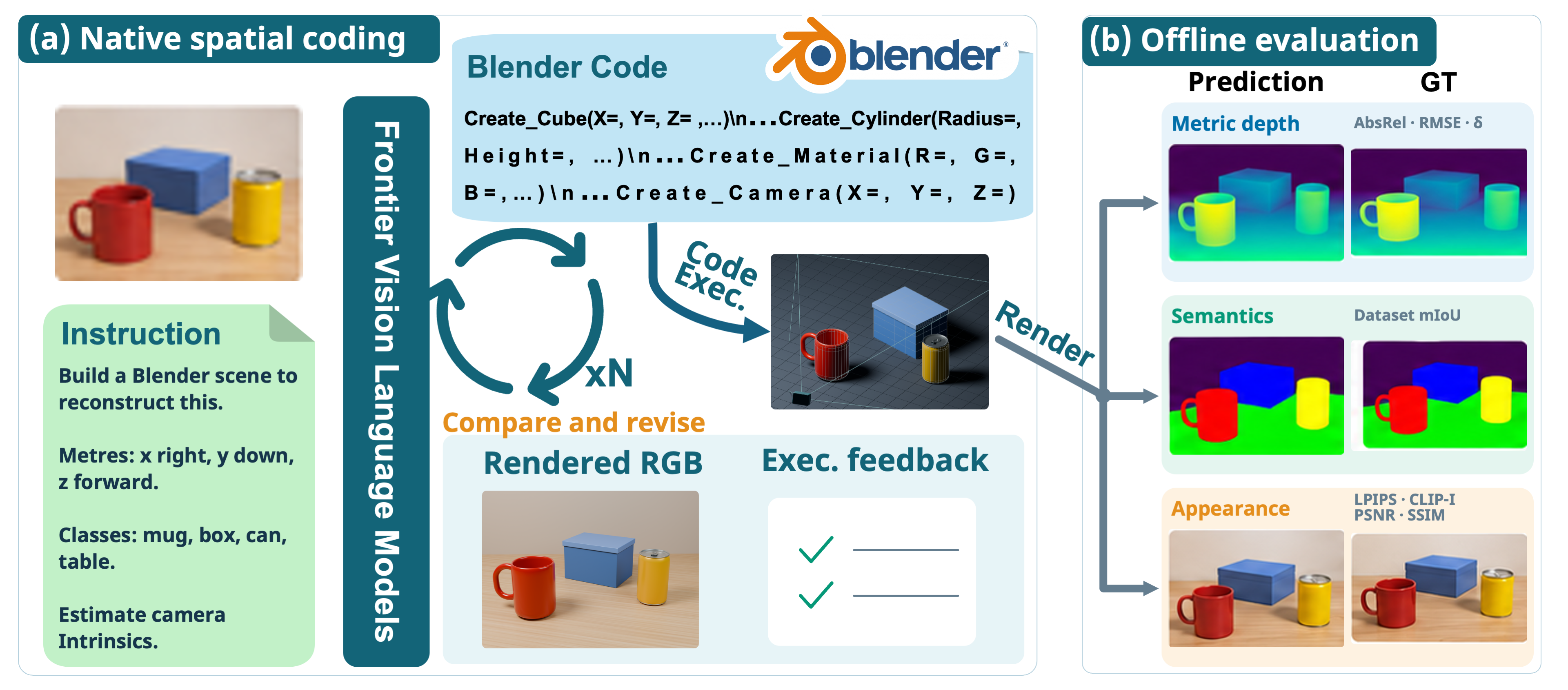}
  \caption{\textbf{Overview of Spatial Coding First Exam.} \textbf{(a)} Given an RGB image and task instructions specifying metric units, coordinate conventions, and semantic classes, a VLM reconstructs the scene as executable Blender code and estimates camera intrinsics. The model iteratively revises its code using execution feedback and rendered RGB previews. \textbf{(b)} The final scene is rendered at the target viewpoint to assess metric geometry, semantics, and appearance by comparing depth, semantic maps, and RGB images with their corresponding references. Ground-truth annotations and evaluation scores are reserved for offline use.}
  \label{fig:pipeline}
\end{figure*}

Spatial Coding First Exam evaluates VLMs' ability to reconstruct real scenes as executable programs in metric space. It contains 120 examples from six datasets, with 40 each from tabletop, indoor, and driving environments. Generated scenes are jointly evaluated for geometry, semantics, and appearance (Figure~\ref{fig:pipeline}).

\subsection{Task Definition}
\label{sec:task}

Given RGB observations and a public task specification, a VLM generates an explicit Blender scene with geometry, semantic assignments, and appearance parameters. The main setting uses one target image \(I\) without numerical camera calibration. The specification \(P\) provides image dimensions, coordinate conventions, units, and the dataset's complete class vocabulary. The agent outputs a scene program \(\Gamma\) and estimated intrinsics \(\widehat{K}\), evaluated as

\begin{equation}
\begin{aligned}
(\Gamma^{*},\widehat{K}^{*})
  &=\mathcal{A}_{\theta}(I,P), \\
(\widehat{I},\widehat{D},\widehat{M})
  &=\mathcal{R}\!\left(\mathcal{E}(\Gamma^{*}),\widehat{K}^{*}\right),
\end{aligned}
\label{eq:spatial_coding}
\end{equation}

where \(\mathcal{E}\) executes the last valid program and \(\mathcal{R}\) renders RGB, depth, and semantic maps. Mesh geometry uses the target camera frame (\(x\) right, \(y\) down, \(z\) forward), with lengths in metres and optical-axis depth. Reference-image projection or texturing is prohibited.

\subsection{Native Spatial Coding Protocol}
\label{sec:native_coding}

The evaluated VLM uses its existing weights to infer scene geometry, scale, layout, semantics, materials, lighting, and any unknown camera intrinsics. External perception or 3D-generation models and retrieved or prebuilt assets are excluded. Blender supplies execution feedback and RGB previews. With the input observations retained in context, the same VLM can revise its program and camera estimate. Reference depth, semantic annotations, and scores are available only to the offline evaluator.

The number of refinement rounds $N$ varies across reconstructions. We select the last valid build at termination and record runs without one as generation failures.

\subsection{Benchmark Construction and Inputs}
\label{sec:benchmark_inputs}

Each dataset contributes 20 examples: YCB-Video~\cite{xiang2018posecnn} and GraspNet~\cite{fang2020graspnet} for tabletop, ScanNet~\cite{dai2017scannet} and ScanNet++~\cite{yeshwanth2023scannetpp} for indoor scenes, and KITTI 2015~\cite{menze2015object} and nuScenes~\cite{caesar2020nuscenes} for driving. Every example contains a target image and four auxiliary views, totaling 600 RGB images. Four input conditions use an uncalibrated target image, a calibrated target image, or calibrated three-view inputs with narrow or wide baselines. Each three-view input contains the target and two auxiliary views. Calibration supplies intrinsics and relative poses with metric translations. All conditions share the target and reference annotations.

Depth references come from RGB-D sensors for YCB-Video and ScanNet, RealSense for GraspNet, scan-mesh ray casting for ScanNet++, official stereo disparity for KITTI 2015, and single-sweep LiDAR projection for nuScenes. Source-specific valid regions are retained. Semantic annotations retain dataset labels, class mappings, and AI-assisted annotation provenance. Evaluation uses 19 classes for KITTI, 16 for nuScenes, 20 for each indoor dataset, and a shared 48-class vocabulary for tabletop. Complete vocabularies are public, while scene labels and masks are reserved for scoring. Results retain the corresponding vocabulary and annotation version.

\section{Experiments}
\label{sec:reconstruction_experiments}

We compare twelve VLM configurations, ablate the input observations for GPT-6 Astra~\cite{openai2026gpt6astra}, and evaluate rendered metric depth against dedicated depth estimators. These experiments test whether accurate geometry accompanies convincing appearance, and how additional visual constraints affect depth accuracy.

\begin{figure*}[t]
  \centering
  \includegraphics[width=\textwidth]{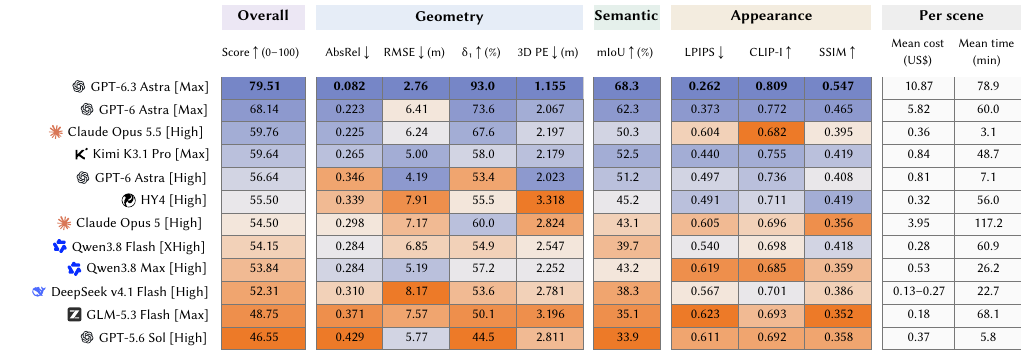}
  \caption{\textbf{Single-view reconstruction from one uncalibrated RGB image across twelve VLM configurations.}
  Overall weights the six datasets equally and determines row order. Brackets indicate reasoning effort.
    3D Point Error (3D PE) averages distances between corresponding visible points and does not enter Overall. Table~\ref{tab:surface_quality} reports Chamfer distance and PSNR.
    Colors rank unrounded scores within each quality column from blue (best) to orange (worst). Bold marks the best score.
    The last two columns show estimated API cost and generation time per scene. DeepSeek's range spans off-peak and peak rates.
  }
  \label{fig:main_reconstruction}
\end{figure*}

\subsection{Experimental Setup}
\label{sec:experiment_setup}

We evaluate twelve VLM configurations on the six-dataset benchmark under the native coding protocol in Section~\ref{sec:method}: GPT-5.6 Sol~\cite{openai2026gpt56}, GPT-6 Astra at High and Max reasoning effort, GPT-6.3 Astra~\cite{openai2026gpt63astra} at Max effort, GLM-5.3 Flash from the GLM-5 family~\cite{glm5team2026glm5vibecodingagentic}, DeepSeek-V4.1 Flash~\cite{xu2026deepseek}, Kimi K3.1 Pro~\cite{team2026kimi}, Qwen3.8 Flash and Max~\cite{qwen2026design}, Claude Opus 5~\cite{anthropic2026opus5} and 5.5~\cite{anthropic2026claudeopus55}, and HY4~\cite{hy42026}. The main input is one RGB image without numerical calibration; reference depth, semantic labels, and scores remain unavailable during generation. We score the last valid reconstruction for each scene.

Depth and appearance scores average evaluated scenes within each dataset; mIoU pools their confusion counts. Macro averages weight the six datasets equally. Overall combines Geometry ($\delta_1$, AbsRel), Semantic (mIoU), and Appearance (SSIM, LPIPS) on a 0--100 scale; see the supplementary material for the full formula. We report $\delta_1$ at a depth-ratio threshold of 1.25 and 95\% confidence intervals from 10,000 paired scene-bootstrap resamples stratified by dataset. For compactness, Figure~\ref{fig:main_reconstruction} omits the looser $\delta_2$ and $\delta_3$ thresholds; neither contributes to Overall. We estimate mean API cost per scene from recorded token counts and the public rates linked in Table~\ref{tab:supp_usage}.

\begin{figure*}[t]
  \centering
  \includegraphics[width=\textwidth]{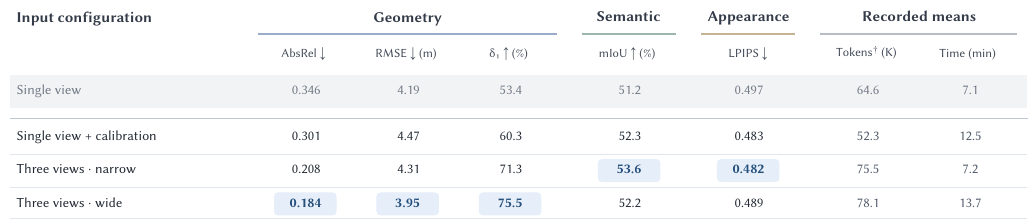}
  \caption{\textbf{Input observation ablation.} We use GPT-6 Astra [High] for this study and evaluate every condition on the same 120 targets. Blue highlights and bold mark the best value among the three calibrated conditions, which share the same generation setup. The gray row is the uncalibrated reference. Resource columns give means per scene (K: thousand tokens). $^{\dagger}$~Some requests did not return token counts, so actual token use may be higher than shown.}
  \label{fig:astra_input_summary}
\end{figure*}

\subsection{Main Results}
\label{sec:main_reconstruction_results}

GPT-6.3 Astra [Max] ranks first with an Overall score of 79.51, ahead of GPT-6 Astra [Max] at 68.14 (Figure~\ref{fig:main_reconstruction}). Geometry accounts for 7.43 of the 11.37 points separating them. GPT-6.3 Astra [Max] has the lowest 3D Point Error on all six datasets, averaging 1.155\,m (Table~\ref{tab:point_datasets}).

For GPT-6 Astra, increasing reasoning effort from High to Max raises Overall by 11.50 points (56.64 to 68.14) and estimated mean API cost from \$0.81 to \$5.82 per scene. Depth accuracy ($\delta_1$) rises from 53.4\% to 73.6\% and mIoU from 51.2\% to 62.3\%.

\begin{figure*}[t]
  \centering
  \includegraphics[width=\textwidth]{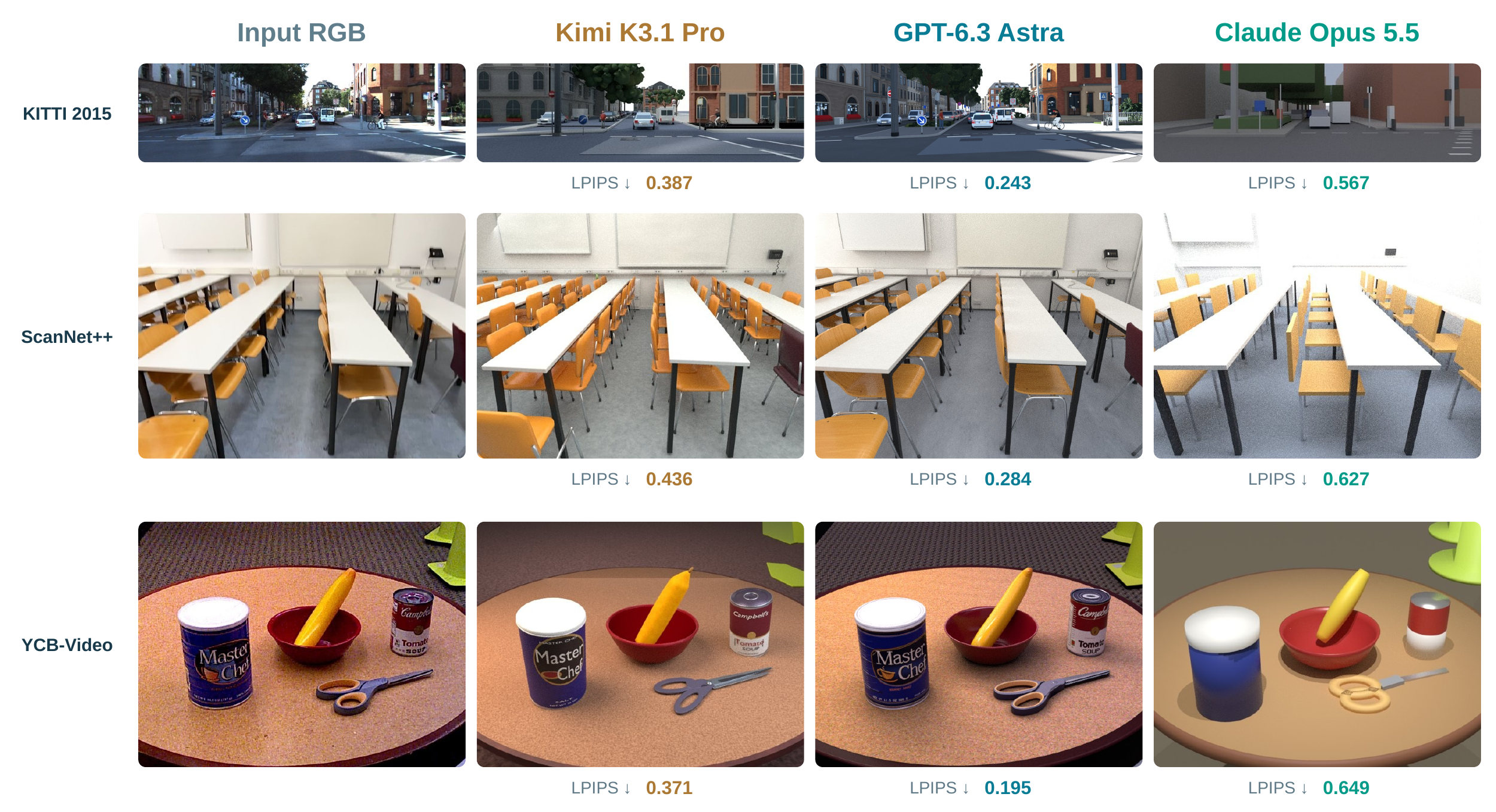}
  \caption{\textbf{Appearance comparison across scene domains.} Input RGB images and target-view renderings from Kimi K3.1 Pro, GPT-6.3 Astra [Max], and Claude Opus 5.5 on KITTI 2015, ScanNet++, and YCB-Video scenes. LPIPS is reported below each rendering; lower values indicate greater perceptual similarity to the input.}
  \label{fig:appearance_comparison}
\end{figure*}

Claude Opus 5.5 and Kimi K3.1 Pro have similar Overall scores (59.76 and 59.64). Opus 5.5 achieves higher depth accuracy ($\delta_1$ of 67.6\% vs.\ 58.0\%), while Kimi has lower LPIPS (0.440 vs.\ 0.604). GPT-6.3 Astra [Max] has the lowest LPIPS among the three models in all three scenes shown in Figure~\ref{fig:appearance_comparison}.

\FloatBarrier\subsection{Input Ablation on GPT-6 Astra}
\label{sec:astra_input_ablation}

We run GPT-6 Astra [High] with a calibrated single view or calibrated three-view inputs of narrow or wide baseline. Each three-view input contains the target and two auxiliary images with intrinsics and metric relative poses. All 360 additional reconstructions are scored on the same targets and masks. The uncalibrated row provides a descriptive reference. Only the three calibrated conditions support controlled comparisons.
\paragraph{Additional views primarily improve metric depth.}
Figure~\ref{fig:astra_input_summary} shows $\delta_1$ rising from 60.3\% with one calibrated view to 71.3\% with narrow-baseline views and 75.5\% with wide-baseline views. The gains are 11.0 points (95\% CI: 7.1--14.9) and 15.3 points (11.0--19.4), while AbsRel falls from 0.301 to 0.208 and 0.184. Wide views outperform narrow views by 4.2 points in $\delta_1$ (0.7--7.9). In contrast, mIoU remains between 52.2\% and 53.6\%, and LPIPS between 0.482 and 0.489; the geometric gains are not accompanied by consistent improvements in the other metric families. Mean recorded tokens increase from 52.3\,K to 75.5\,K and 78.1\,K. For dataset-specific gains and generation-time behavior, see the supplementary material.

\begin{figure*}[t]
  \centering
  \includegraphics[width=\textwidth]{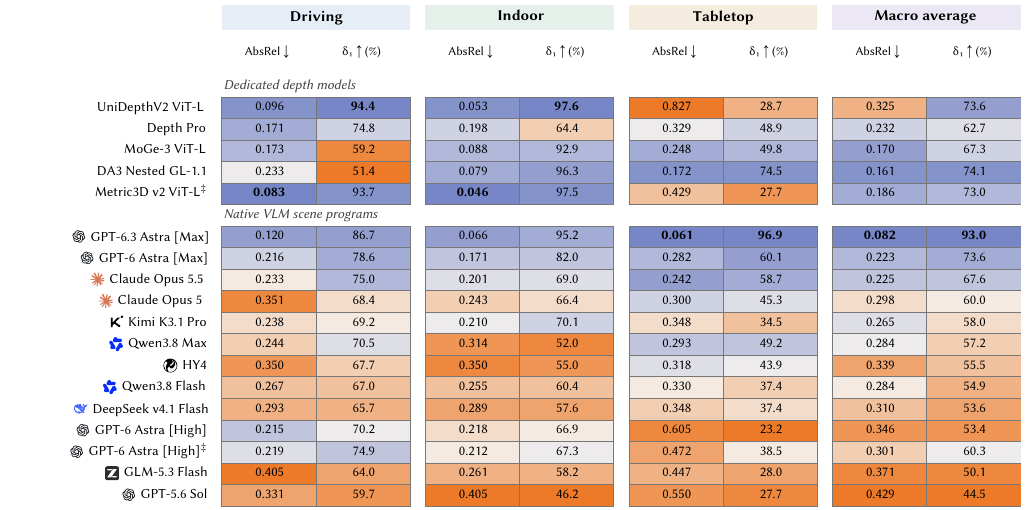}
  \caption{\textbf{Depth comparison across scene domains.} Domain scores average their constituent datasets; the macro average weights all six datasets equally. Within each column, blue indicates a higher rank and orange a lower rank across all methods; bold marks the best value. $^{\ddagger}$~marks calibrated input: the model also receives true camera intrinsics. All methods use the same depth references and valid pixels, without rescaling predictions to match reference depth.}
  \label{fig:depth_comparison}
\end{figure*}
\FloatBarrier
\subsection{Comparison with Metric-Depth Models}
\label{sec:depth_model_comparison}

UniDepthV2~\cite{piccinelli2025unidepthv2}, Depth Pro~\cite{bochkovskii2025depthpro}, MoGe-3~\cite{kong2026moge3}, and Depth Anything 3 (DA3 Nested GL-1.1)~\cite{lin2025depthanything3} receive the same uncalibrated target RGB images. Metric3D v2~\cite{hu2024metric3dv2} and calibrated GPT-6 Astra [High] receive true intrinsics and are marked with $\ddagger$ in their respective groups. All five dedicated methods produce 120 scored depth maps. Predictions use the same metric-depth references, validity masks, and target-view scoring as VLM reconstructions, with no reference-based scale alignment. 

\paragraph{GPT-6.3 Astra [Max] leads all five dedicated models in macro-average AbsRel and $\delta_1$.}
From a single uncalibrated RGB image, GPT-6.3 Astra [Max] generates a scene program whose rendered depth achieves an AbsRel of 0.0824 and a $\delta_1$ of 92.95\% across the six equally weighted datasets (Figure~\ref{fig:depth_comparison}). Depth Anything 3 (DA3), the strongest dedicated model on both metrics, achieves 0.1615 and 74.08\%. This gives GPT-6.3 Astra [Max] 48.95\% lower AbsRel and an 18.87 percentage point advantage in $\delta_1$. The percentage reduction uses unrounded errors.

The ranking changes by domain. On tabletop scenes, GPT-6.3 Astra [Max] reaches 96.9\% $\delta_1$, ahead of DA3 at 74.5\%. UniDepthV2 leads on driving scenes (94.4\% vs.\ 86.7\%) and indoors (97.6\% vs.\ 95.2\%). These comparisons measure depth accuracy on the benchmark targets. They do not measure inference efficiency or rule out training-data overlap.

\clearpage
\subsection{How VLMs Encode Metric Scale in Scene Programs}
\label{sec:metric_scale}

Scale ambiguity is inherent in monocular reconstruction. Even with known intrinsics, uniform scaling about the camera centre preserves the image projection. To examine how VLMs encode metric scale, we analyse six scene programs generated by GPT-6.3 Astra [Max], one per dataset (Table~\ref{tab:metric_scale}).

In driving scenes, a single assumption determines many distances. A viewing ray \(\mathbf r\) intersects the road plane \(\mathbf n^\top\mathbf X=d\) at \(\mathbf X=d\mathbf r/(\mathbf n^\top\mathbf r)\), where \(\mathbf n\) is a unit normal. The assumed camera height \(d\) thus sets the scale of the road layout in KITTI and the lane width in nuScenes.

\begin{table}[!ht]
  \centering
  \caption{\textbf{Sources of metric scale across scene domains.} Each row illustrates one GPT-6.3 Astra [Max] program. Scale error is \(\lvert\operatorname{median}_{p}(\widehat D_p/D_p)-1\rvert\) over jointly valid pixels. We report the median across all 20 scenes per dataset.}
  \label{tab:metric_scale}
  \small
  \setlength{\tabcolsep}{4pt}
  \renewcommand{\arraystretch}{1.09}
  \begin{tabularx}{\linewidth}{@{}lll>{\raggedright\arraybackslash}Xr@{}}
    \toprule
    Domain & Dataset & Metric assumption & Geometric operation & Scale error \\
    \midrule
    \multirow{2}{*}{Driving}
      & KITTI & Camera height \(1.65\,\mathrm{m}\) & Back-project road edges onto the ground & \(1.71\%\) \\
      & nuScenes & Camera height \(1.535\,\mathrm{m}\) & Infer lane width from two road points & \(2.10\%\) \\
    \cmidrule(lr){1-5}
    \multirow{2}{*}{Room}
      & ScanNet & Chair height \(0.82\,\mathrm{m}\) & Locate chairs from their backrest tops & \(3.57\%\) \\
      & ScanNet++ & Worktop height \(0.905\,\mathrm{m}\) & Infer cup depth from worktop contact & \(3.10\%\) \\
    \cmidrule(lr){1-5}
    \multirow{2}{*}{Tabletop}
      & YCB-Video & Initial carton width \(8.4\,\mathrm{cm}\) & Construct a footprint from a visible corner & \(4.00\%\) \\
      & GraspNet & Tabletop distance \(0.398\,\mathrm{m}\) & Rescale the scene about the camera & \(2.65\%\) \\
    \bottomrule
  \end{tabularx}
\end{table}

In rooms, furniture defines additional reference planes. In ScanNet++, the assumed camera and worktop heights place the cup base \(0.480\,\mathrm{m}\) below the camera. With the camera and contact pixel fixed, raising the assumed worktop height by \(5\,\mathrm{cm}\) would reduce the inferred depth of the cup base by \(0.05/0.48 \approx 10.4\%\).

The tabletop programs separate local dimensions from global scale. In YCB-Video, the assumed width of a carton determines the offset between adjacent corners. In GraspNet, scaling all object sizes and positions together increases the camera-to-table distance from \(0.368\) to \(0.398\,\mathrm{m}\) without changing the projected layout.

The assumed chair height and carton width serve as scale references in the generated programs, much like the ``accidental rulers'' in MAGE~\cite{he2026mage}. Spatial coding makes the assumptions behind a depth estimate explicit and testable. For the cup, one can trace its depth to two height estimates and vary each independently. This interpretability concerns the generated geometry and does not require access to the VLM's internal reasoning.

\section{From Spatial Code to Action}
\label{sec:downstream_validation}

We test whether a plan developed in a reconstructed scene transfers to the original environment. The simulator and hardware studies use separate tasks and inputs from the 120-scene reconstruction benchmark. We use models from the GPT Astra for all experiments in this section.
\subsection{Sim2Sim2Sim}
\label{sec:sim2sim2sim}

\paragraph{Experimental setup.}
We evaluate driving (CARLA), indoor navigation (AI2-THOR), and tabletop manipulation (RoboTwin/SAPIEN), with five scenes per domain and three trials per scene.
Four conditions compare \textbf{RGB direct planning}, \textbf{RGB reconstruction}, \textbf{depth-assisted reconstruction}, and \textbf{Native GT Oracle} planning with original geometry and physics, giving \textbf{180 trials} in total.
The two reconstruction conditions search for plans with the same planning budget.
Plans developed in code-reconstructed simulations are frozen before replay in independently reset original scenes, with success requiring both planning acceptance and successful replay.

\begin{figure*}[t]
  \centering
  \begingroup
\setlength{\unitlength}{\dimexpr\linewidth/2591\relax}%
\begin{picture}(2591,1431)
  \put(0,0){\includegraphics[width=2591\unitlength]{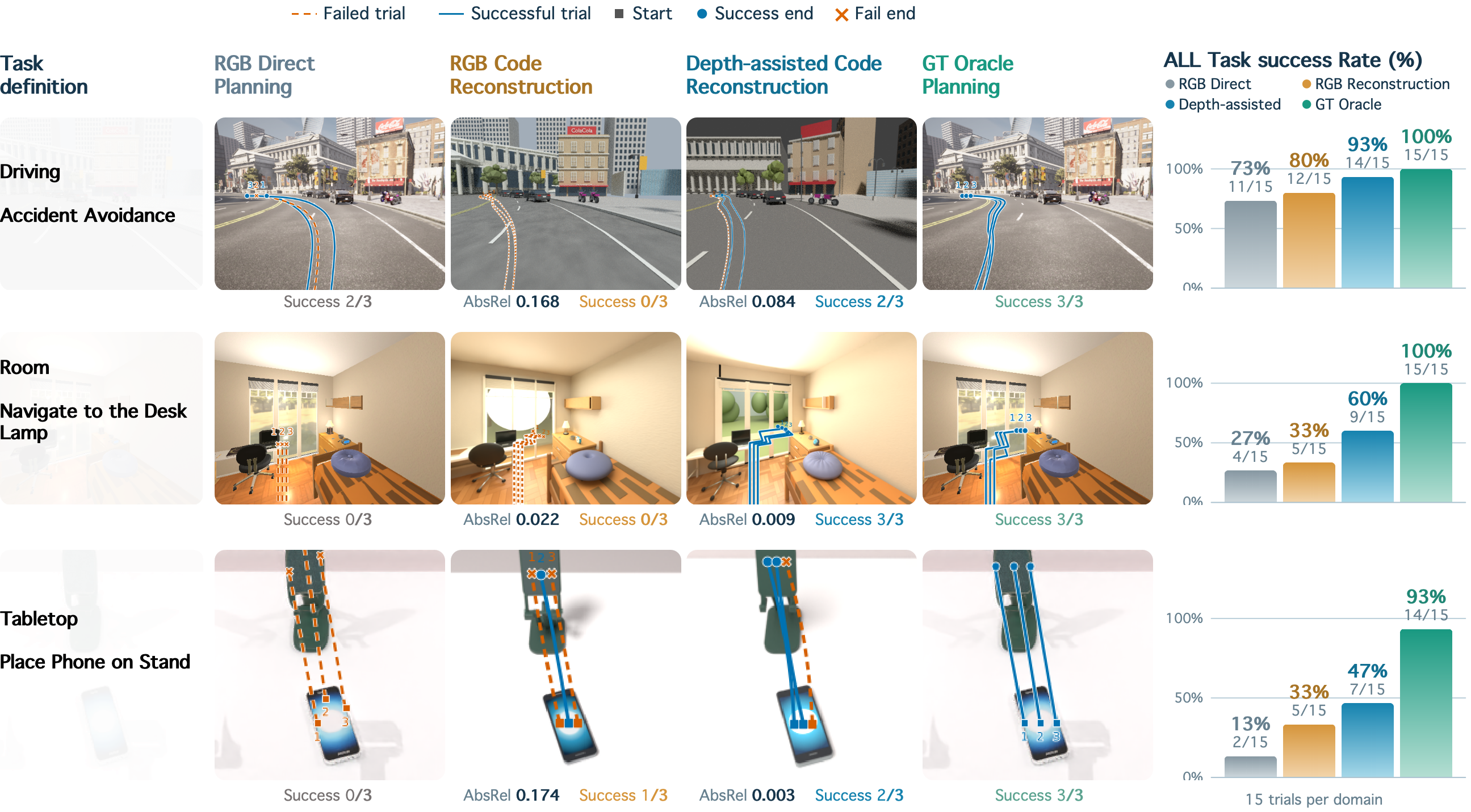}}
  \put(2042,1300){\color{white}\rule{480\unitlength}{50\unitlength}}
  \put(2050,1313){\resizebox{529\unitlength}{!}{%
    \fontfamily{phv}\bfseries\selectfont\color[RGB]{22,53,75}Overall Task Success Rate (\%)}}
\end{picture}%
\endgroup
  \caption{\textbf{Reconstruction accuracy and downstream task success.} Selected examples compare four conditions for accident avoidance, desk-lamp navigation, and phone placement. Labels show AbsRel and end-to-end successes out of three trials. The desk-lamp AbsRel excludes a band around the window. Domain averages use all valid pixels. Blue solid and orange dashed lines indicate successful and failed trials. Phone-placement overlays include endpoint summaries and unexecuted direct-planning proposals. Bars aggregate all 15 trials per condition in each domain.}
  \label{fig:sim2sim2sim}
\end{figure*}

\paragraph{Results.}
Across the five scenes in each domain, depth assistance lowers mean AbsRel and raises end-to-end successes from 12 to 14 of 15 trials in driving, 5 to 9 indoors, and 5 to 7 on the tabletop (Figure~\ref{fig:sim2sim2sim}). For accident avoidance and phone placement, AbsRel falls from 0.1684 to 0.0842 and from 0.1738 to 0.0025, respectively.

For desk-lamp navigation (R3), depth assistance reduces AbsRel from 0.0223 to 0.0091 outside the band around the window, but increases it from 0.0231 to 0.0267 across all valid pixels. Both conditions succeed in all three diagnostic replays. Only the depth-assisted plans pass the planning checks, so end-to-end success rises from 0/3 to 3/3. This example suggests that image-wide depth error can mask improvements in task-relevant geometry for planning.
\subsection{Real2Sim2Real}
\label{sec:real2sim2real}

\begin{figure}[t]
  \centering
  \includegraphics[width=0.85\linewidth]{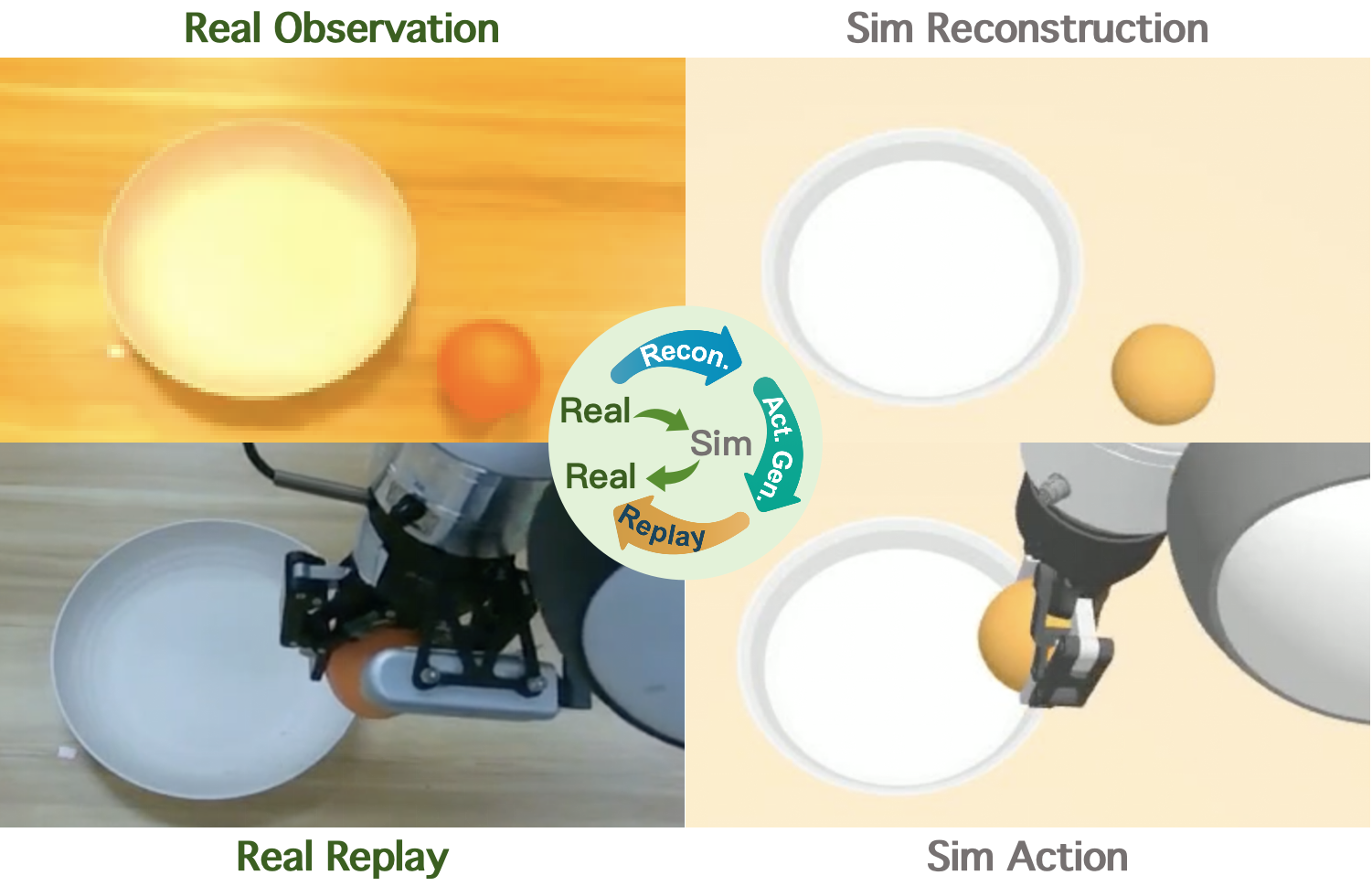}
  \caption{\textbf{Real2Sim2Real workflow.} Two calibrated RGB views support metric scene reconstruction. The reconstructed scene is used for trajectory exploration in simulation, followed by replay on the physical robot. The orange task illustrates the three stages.}
  \label{fig:real2sim2real}
\end{figure}

\paragraph{Experimental setup.}
We compare fixed replay and online RGB control on three tasks with a Franka robot: placing an orange on a plate, placing an orange and an apple on a plate, and pouring water.
Both modes use calibrated $640\times480$ external and wrist-camera RGB views. Fixed replay executes a trajectory prepared in simulation without further model calls (Figure~\ref{fig:real2sim2real}). Online control requests up to five waypoints per call using fresh observations. Appendix~\ref{sec:appendix_real2sim2real} summarizes recorded usage and links to the task videos.

\paragraph{Task outcomes and model usage.}
Both methods completed the two-fruit task (Table~\ref{tab:real2sim2real_usage}). Fixed replay used 46.2\% fewer recorded tokens than online control (173,101 vs.\ 321,762).
\begin{table}[htbp]
  \centering
  \caption{\textbf{Real2Sim2Real task outcomes and model usage.} Calls are grouped by whether they occurred before or during physical execution. Token totals include the full recorded cost of preparing each fixed plan.}
  \label{tab:real2sim2real_usage}
  \begingroup
  \footnotesize
  \setlength{\tabcolsep}{4pt}
  \renewcommand{\arraystretch}{1.2}
  \begin{tabularx}{\textwidth}{l>{\raggedright\arraybackslash}Xcrr}
    \toprule
    \rowcolor{suppheader}
    \cellcolor{suppheader}Task & \cellcolor{suppheader}Execution mode & \cellcolor{suppsemantic}\shortstack{Reported\\outcome} & \cellcolor{suppheader}\shortstack{Calls\\before / during} & \cellcolor{suppheader}\shortstack{Recorded\\tokens} \\
    \midrule
    Orange & Reconstruction + fixed replay & \cellcolor{suppcomplete}Success & \cellcolor{suppneutral}9 / 0 & \cellcolor{suppneutral}107,923 \\
    Orange & Online RGB control & \cellcolor{suppcomplete}Success & \cellcolor{suppneutral}0 / 22 & \cellcolor{suppneutral}218,333 \\
    \midrule
    Orange + apple & Reconstruction + fixed replay & \cellcolor{suppcomplete}Success & \cellcolor{suppneutral}9 / 0 & \cellcolor{suppneutral}173,101 \\
    Orange + apple & Online RGB control & \cellcolor{suppcomplete}Success & \cellcolor{suppneutral}0 / 26 & \cellcolor{suppneutral}321,762 \\
    \midrule
    Liquid pouring & RGB reconstruction + replay & \cellcolor{suppcomplete}Success & \cellcolor{suppneutral}9 / 0 & \cellcolor{suppneutral}306,717 \\
    Liquid pouring & Online RGB control (trial 1) & \cellcolor{suppincomplete}Fail & \cellcolor{suppneutral}0 / 11 & \cellcolor{suppneutral}93,606 \\
    Liquid pouring & Online RGB control (trial 2) & \cellcolor{suppincomplete}Fail & \cellcolor{suppneutral}0 / 26 & \cellcolor{suppneutral}234,362 \\
    \bottomrule
  \end{tabularx}
  \endgroup\par\vspace{1pt}
\end{table}
\FloatBarrier

\begin{figure}[htbp]
  \centering
  \includegraphics[width=0.75\linewidth]{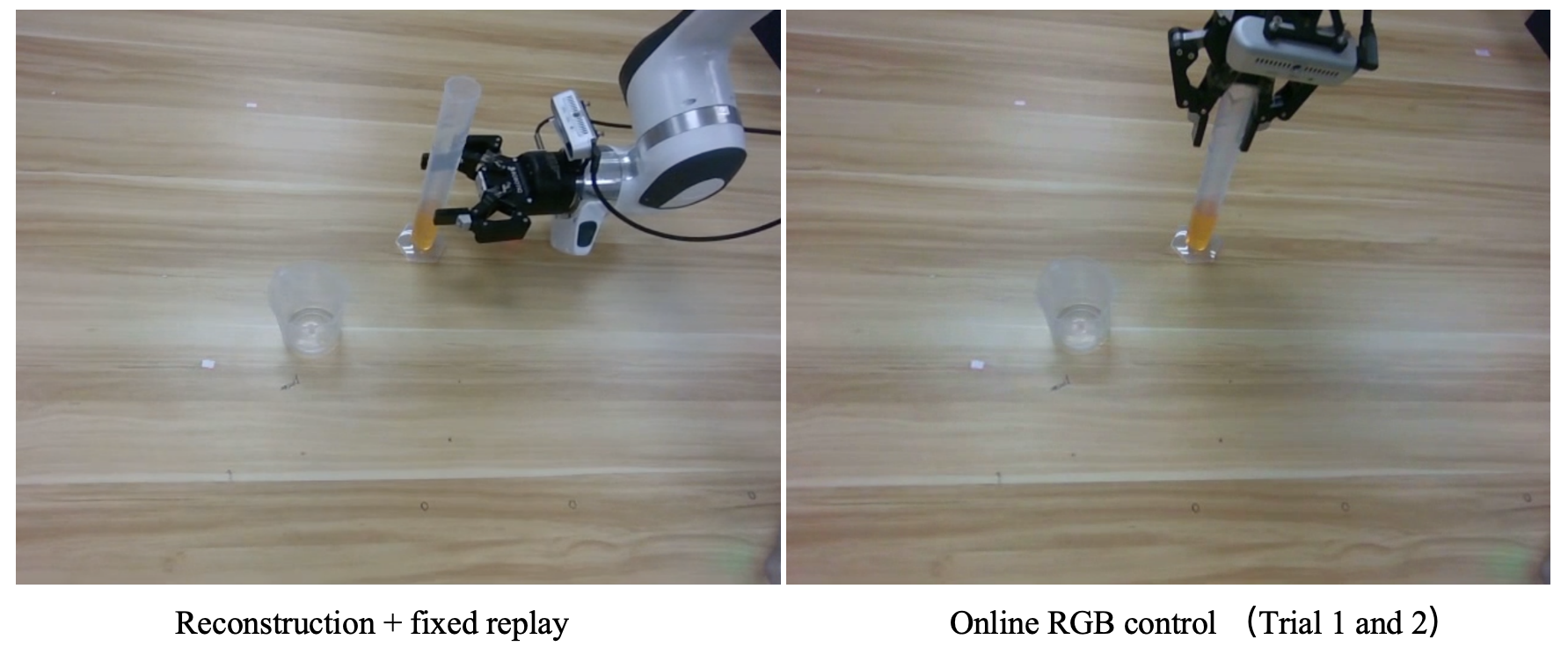}
  \caption{\textbf{Grasp selection for liquid pouring.} The fixed plan grasps the body of the cylinder (left). Both online RGB trials use a grasp near the rim (right).}
  \label{fig:pouring_grasps}
\end{figure}

\paragraph{Grasp selection for liquid pouring.}
Figure~\ref{fig:pouring_grasps} shows where the gripper held the graduated cylinder.
Following the trajectory planned in simulation, the robot grasped the cylinder below the rim, keeping the opening clear as it poured the water. It then returned the cylinder to the table.
Both online trials grasped the cylinder near the rim and lifted it. The first stopped during the tilt when the arm exceeded its tracking-error threshold. In the second, the arm obscured the opening in the external view, and the wrist view no longer showed its position relative to the cup. Neither trial completed the pour.

\section{Limitations and Conclusion}
\label{sec:conclusion}

\paragraph{Limitations.}
The benchmark evaluates static scenes. It does not model articulated parts such as door hinges or their joint limits. Budget constraints excluded Fable 5.1 and 5.2 in Claude Code. We tested physical transfer only on tabletop tasks. The small number of trials and differences in task configurations limit comparisons of reliability and cost across tasks.

\paragraph{Conclusion.}
\emph{Spatial Coding First Exam} evaluates how well vision-language models can reconstruct real scenes at metric scale by writing executable 3D code. Across six datasets, GPT-6.3 Astra achieved higher average depth accuracy from a single image than any of the five depth specialists we tested. In separate experiments, a robot successfully carried out tabletop tasks using plans developed in reconstructed scenes. We hope this benchmark helps researchers track progress in spatial coding and study when more accurate reconstructions lead to more reliable planning and execution.

\newgeometry{textwidth=6.90in,top=0.68in,bottom=0.72in}
\small
\captionsetup{font=footnotesize}
\pdfbookmark[0]{Supplementary Material}{supplementary}
\begin{center}
  {\Large\bfseries Supplementary Material\par}
\end{center}
\pdfbookmark[1]{Abstract}{supp.abstract}
\noindent\textbf{Abstract.}
This supplement presents metric definitions and resource usage statistics (\hyperref[sec:additional_reconstruction]{Section~\ref*{sec:additional_reconstruction}}), followed by input-ablation results and generation times (\hyperref[sec:appendix_input_ablation]{Section~\ref*{sec:appendix_input_ablation}}). Sim2Sim2Sim results cover task outcomes and the association between reconstruction quality and action success (\hyperref[sec:appendix_sim2sim2sim]{Section~\ref*{sec:appendix_sim2sim2sim}}). The Real2Sim2Real appendix gives preparation costs and a video index (\hyperref[sec:appendix_real2sim2real]{Section~\ref*{sec:appendix_real2sim2real}}). We also provide reconstruction comparisons across six datasets (\hyperref[sec:appendix_more_visualization]{Section~\ref*{sec:appendix_more_visualization}}) and VLM prompt examples for driving, room, and tabletop scenes (\hyperref[sec:appendix_prompt_examples]{Section~\ref*{sec:appendix_prompt_examples}}).
Section~\ref{sec:benchmark_construction} describes scene selection, camera baselines, and reference annotations.
\par\smallskip
\appendix
\counterwithin{figure}{section}
\renewcommand{\thefigure}{\thesection\arabic{figure}}
\renewcommand{\theHfigure}{appendix.\thesection.\arabic{figure}}
\counterwithin{table}{section}
\renewcommand{\thetable}{\thesection\arabic{table}}
\renewcommand{\theHtable}{appendix.\thesection.\arabic{table}}
\counterwithin{equation}{section}
\renewcommand{\theequation}{\thesection\arabic{equation}}
\section{Evaluation Metrics and Resource Usage Statistics}
\label{sec:additional_reconstruction}

\subsection{Metric definitions and Overall formula}
\label{sec:appendix_evaluation}
\paragraph{Depth.}
Depth is camera-$z$ in metres, evaluated at native resolution without scale alignment. Let $V$ contain finite, positive ground-truth depths allowed by the dataset mask, $g_i$ be ground truth, and $p_i$ be prediction. Set $b_i=1$ for finite, positive predictions and $0$ otherwise; use $\tilde p_i=\max(p_i,10^{-3})$ when $b_i=1$ and $10^{-3}$ otherwise. With $\langle\cdot\rangle_V$ denoting a pixel mean, the depth metrics~\cite{eigen2014depth} are
\[
\mathrm{AbsRel}=\left\langle\frac{|\tilde p_i-g_i|}{g_i}\right\rangle_V,\quad
\mathrm{RMSE}=\sqrt{\left\langle(\tilde p_i-g_i)^2\right\rangle_V},\quad
\delta_1=\left\langle b_i\,\mathbf{1}\!\left[\max\!\left(\frac{\tilde p_i}{g_i},\frac{g_i}{\tilde p_i}\right)<1.25\right]\right\rangle_V.
\]
Missing predictions remain in the denominator and fail $\delta_1$. RMSE is in metres; AbsRel and $\delta_1$ are dimensionless. Lower errors and higher $\delta_1$ are better. For the reconstruction benchmark, no additional maximum-depth cutoff is applied.

\paragraph{Semantics.}
For each dataset, we pool per-class true-positive (TP), false-positive (FP), and false-negative (FN) counts across evaluated scenes, then average $\mathrm{TP}/(\mathrm{TP}+\mathrm{FP}+\mathrm{FN})$ over classes with nonzero union~\cite{everingham2010voc}. Higher mIoU is better. Ground-truth ignore labels are excluded; unknown predicted labels count as false negatives. The primary mIoU includes background when it is an evaluated class, including in YCB-Video and GraspNet.

\paragraph{Appearance.}
We area-downsample sRGB images to a maximum long edge of 512 pixels, preserving aspect ratio. PSNR is $-10\log_{10}(\mathrm{MSE})$ in dB for RGB values in $[0,1]$. RGB SSIM~\cite{wang2004ssim} averages channels and valid $11\!\times\!11$ Gaussian windows ($\sigma=1.5$, $K_1=0.01$, $K_2=0.03$, population covariance). LPIPS~\cite{zhang2018perceptual} uses AlexNet v0.1 with inputs in $[-1,1]$. CLIP-I is the cosine similarity between image embeddings from CLIP ViT-L/14@336px~\cite{radford2021clip}, using aspect-preserving bicubic resizing, centered gray padding to $336\!\times\!336$, and CLIP normalization. Lower LPIPS and higher PSNR, SSIM, and CLIP-I are better. Where an RGB validity mask is provided, invalid pixels are filled with $(127,127,127)$ in 8-bit sRGB before resizing and normalization; PSNR and spatial LPIPS use fully valid resized pixels, SSIM uses fully valid windows, and CLIP-I uses the neutral-filled image.

\begingroup
\addtolength{\abovedisplayskip}{-3pt}
\addtolength{\belowdisplayskip}{-3pt}
\paragraph{Aggregation and normalization.}
Depth and appearance metrics are arithmetic scene means within each dataset; mIoU uses the pooled counts above. For dataset $d$, let $c(x)=\min(1,\max(0,x))$. We define
\begin{equation}
\begin{aligned}
G_d &= \tfrac12\left[c(\delta_{1,d})+\frac{1}{1+\mathrm{AbsRel}_d}\right],
& S_d &= c(\mathrm{mIoU}_d),\\
A_d &= \tfrac12\left[c(\mathrm{SSIM}_d)+c(1-\mathrm{LPIPS}_d)\right].
\end{aligned}
\label{eq:supp_components}
\end{equation}
We express $\delta_1$ and mIoU as fractions and weight all six datasets equally in the 0--100 Overall score.
\begin{equation}
\mathrm{Overall}=\frac{100}{6}\sum_{d=1}^{6}\left(0.50G_d+0.25S_d+0.25A_d\right).
\label{eq:supp_overall}
\end{equation}
We assign 50\% of the weight to geometry because our primary goal is metric-scale reconstruction. Accurate distances and object positions guide physical actions such as navigation and grasping. The interactive leaderboard on our project page lets researchers adjust all three weights to suit their research questions and see how the rankings change.

We transform AbsRel within each dataset and report unclipped SSIM and LPIPS. RMSE, PSNR, CLIP-I, $\delta_2$ and $\delta_3$ (thresholds $1.25^2$ and $1.25^3$) do not enter Overall.
\par\smallskip
\noindent\textbf{Why we report 3D errors separately.}
3D Point Error (3D PE) and Chamfer distance (CD) measure visible surface displacement in metres. A 10\% depth error corresponds to 2\,m at 20\,m but only 5\,cm at 0.5\,m. Both exclude missing predictions, so leaving difficult regions uncovered can reduce the measured error. Including them in Overall would require a reference scale and a penalty for missing depth. We therefore score geometry using dimensionless AbsRel and $\delta_1$ over all valid reference pixels. We report 3D PE and CD alongside coverage in Section~\ref{sec:visible_surface}.
\par\endgroup

\subsection{Resource usage statistics}
\label{sec:appendix_resource_accounting}
Table~\ref{tab:supp_usage} covers 12 VLM configurations and three calibrated input conditions. Token coverage counts scenes with complete usage records across all attempts. The request column counts individual requests flagged for missing usage in the logs. For Claude Opus 5, 27 such requests span 19 scenes, and nine additional scenes have incomplete attempt histories.

We sum input tokens (including cached context) and output tokens (including reasoning) across recorded requests. We price cache hits at each provider's discounted rate. For Qwen3.8 Flash, cache hits account for 97.3\% of input tokens, helping explain the estimated cost of \$0.28 per scene.

We use public API prices from December 22, 2026 for GPT-6.3 Astra and November 23, 2026 for the other models. For comparability, we use standard short-context rates for all OpenAI models. Applying long-context rates to the 69 recorded GPT-6.3 Astra requests above 272,000 input tokens raises its estimated cost from \$10.87 to \$11.94 per scene.%

\par\medskip\noindent\begin{minipage}{\textwidth}\captionsetup{hypcap=false}
  \centering
  \captionof{table}{\textbf{Mean resource usage and estimated API cost per scene.} K denotes $10^3$ tokens. Each dollar amount links to the provider's price list. The DeepSeek range uses off-peak and peak rates. Equivalent API costs are estimated from recorded token usage at public API rates. We include known usage from scenes with incomplete records. We do not impute missing usage, so reported token use and equivalent API costs may be understated.}
  \label{tab:supp_usage}
  \begingroup
  \footnotesize
  \setlength{\tabcolsep}{4pt}
  \renewcommand{\arraystretch}{0.85}
  \begin{tabularx}{\textwidth}{@{}lRRRRRR@{}}
    \toprule
    \cellcolor{suppheader}Model / input & \cellcolor{suppheader}Scenes & \cellcolor{suppheader}\shortstack[r]{Token\\coverage} & \cellcolor{suppheader}\shortstack[r]{Requests with\\unknown usage} & \cellcolor{suppheader}\shortstack[r]{Mean tokens\\(K)} & \cellcolor{suppheader}\shortstack[r]{Mean time\\(min)} & \cellcolor{suppheader}\shortstack[r]{Mean cost\\(US\$)} \\
    \midrule
    GPT-6.3 Astra [Max] & 120 & 100/120 & 168 & \cellcolor{suppneutral}1,115.1 & \cellcolor{suppneutral}78.9 & \cellcolor{suppneutral}\href{https://developers.openai.com/api/docs/models/gpt-6.3-astra}{10.87} \\
    GPT-6 Astra [Max] & 120 & 99/120 & 62 & \cellcolor{suppneutral}281.5 & \cellcolor{suppneutral}60.0 & \cellcolor{suppneutral}\href{https://developers.openai.com/api/docs/models/gpt-6-astra}{5.82} \\
    Claude Opus 5.5 [High] & 120 & 116/120 & 9 & \cellcolor{suppneutral}55.2 & \cellcolor{suppneutral}3.1 & \cellcolor{suppneutral}\href{https://platform.claude.com/docs/en/about-claude/pricing}{0.36} \\
    Kimi K3.1 Pro [Max] & 120 & 98/120 & 25 & \cellcolor{suppneutral}652.0 & \cellcolor{suppneutral}48.7 & \cellcolor{suppneutral}\href{https://platform.kimi.ai/}{0.84} \\
    GPT-6 Astra [High] & 120 & 118/120 & 3 & \cellcolor{suppneutral}64.6 & \cellcolor{suppneutral}7.1 & \cellcolor{suppneutral}\href{https://developers.openai.com/api/docs/models/gpt-6-astra}{0.81} \\
    HY4 [High] & 120 & 115/120 & 6 & \cellcolor{suppneutral}939.3 & \cellcolor{suppneutral}56.0 & \cellcolor{suppneutral}\href{https://www.tencentcloud.com/document/product/1300/78937}{0.32} \\
    Claude Opus 5 [High] & 120 & 92/120 & 27 & \cellcolor{suppneutral}510.1 & \cellcolor{suppneutral}117.2 & \cellcolor{suppneutral}\href{https://platform.claude.com/docs/en/about-claude/pricing}{3.95} \\
    Qwen3.8 Flash [XHigh] & 120 & 110/120 & 11 & \cellcolor{suppneutral}11,957.9 & \cellcolor{suppneutral}60.9 & \cellcolor{suppneutral}\href{https://www.alibabacloud.com/help/en/model-studio/qwen3-8-flash}{0.28} \\
    Qwen3.8 Max [High] & 120 & 104/120 & 16 & \cellcolor{suppneutral}685.4 & \cellcolor{suppneutral}26.2 & \cellcolor{suppneutral}\href{https://www.alibabacloud.com/help/en/model-studio/qwen3-8-max}{0.53} \\
    DeepSeek-V4.1 Flash [High] & 120 & 94/120 & 61 & \cellcolor{suppneutral}3,999.6 & \cellcolor{suppneutral}22.7 & \cellcolor{suppneutral}\href{https://api-docs.deepseek.com/quick_start/pricing/}{0.13--0.27} \\
    GLM-5.3 Flash [Max] & 120 & 109/120 & 12 & \cellcolor{suppneutral}1,683.5 & \cellcolor{suppneutral}68.1 & \cellcolor{suppneutral}\href{https://docs.z.ai/guides/overview/pricing}{0.18} \\
    GPT-5.6 Sol [High] & 120 & 116/120 & 4 & \cellcolor{suppneutral}92.1 & \cellcolor{suppneutral}5.8 & \cellcolor{suppneutral}\href{https://developers.openai.com/api/docs/models/gpt-5.6-sol}{0.37} \\
    \midrule
    \rowcolor{suppheader}\multicolumn{7}{l}{GPT-6 Astra [High], calibrated inputs} \\
    Calibrated single & 120 & 120/120 & 0 & \cellcolor{suppneutral}52.3 & \cellcolor{suppneutral}12.5 & \cellcolor{suppneutral}\href{https://developers.openai.com/api/docs/models/gpt-6-astra}{0.74} \\
    Three views, narrow & 120 & 120/120 & 0 & \cellcolor{suppneutral}75.5 & \cellcolor{suppneutral}7.2 & \cellcolor{suppneutral}\href{https://developers.openai.com/api/docs/models/gpt-6-astra}{0.98} \\
    Three views, wide & 120 & 119/120 & 1 & \cellcolor{suppneutral}78.1 & \cellcolor{suppneutral}13.7 & \cellcolor{suppneutral}\href{https://developers.openai.com/api/docs/models/gpt-6-astra}{1.02} \\
    \bottomrule
  \end{tabularx}
  \endgroup
\end{minipage}\par\medskip
\subsection{GPT-6.3 Astra [Max] on single RGB images}
\noindent GPT-6.3 Astra [Max] scores highest on GraspNet (84.46) and ScanNet (84.45), with its lowest score on nuScenes (71.29). GraspNet has the highest $\delta_1$ (99.12\%), while YCB-Video has the highest mIoU (83.43\%). Mean recorded usage is 1.115\,M tokens and 78.9 minutes per scene.
\par\medskip
\noindent\begin{minipage}{\linewidth}
\centering
\captionsetup{hypcap=false}
\captionof{table}{\textbf{GPT-6.3 Astra [Max] by dataset.} Scores use unrounded dataset metrics. The final row weights the six datasets equally. PSNR is in dB.}
\label{tab:astra63}
\footnotesize
\setlength{\tabcolsep}{3pt}
\begin{tabular*}{\linewidth}{@{\extracolsep{\fill}}lrrrrrrrr@{}}
\toprule
Dataset & AbsRel $\downarrow$ & $\delta_1$ (\%) $\uparrow$ & mIoU (\%) $\uparrow$ & SSIM $\uparrow$ & LPIPS $\downarrow$ & CLIP-I $\uparrow$ & PSNR $\uparrow$ & Overall $\uparrow$ \\
\midrule
KITTI & 0.0921 & 91.71 & 59.44 & 0.4144 & 0.2630 & 0.8406 & 15.35 & 75.07 \\
nuScenes & 0.1484 & 81.64 & 53.06 & 0.5400 & 0.2725 & 0.8004 & 20.13 & 71.29 \\
ScanNet & 0.0701 & 95.74 & 81.48 & 0.6360 & 0.2937 & 0.8169 & 19.16 & 84.45 \\
ScanNet++ & 0.0612 & 94.72 & 60.88 & 0.6718 & 0.2150 & 0.8283 & 19.27 & 80.67 \\
YCB-Video & 0.0782 & 94.77 & 83.43 & 0.3750 & 0.3049 & 0.7924 & 16.77 & 81.11 \\
GraspNet & 0.0447 & 99.12 & 71.74 & 0.6463 & 0.2213 & 0.7761 & 16.96 & 84.46 \\
\midrule
Macro average & 0.0824 & 92.95 & 68.34 & 0.5473 & 0.2617 & 0.8091 & 17.94 & 79.51 \\
\bottomrule
\end{tabular*}
\end{minipage}
\clearpage
\subsection{Visible-surface geometry and image quality}
\label{sec:visible_surface}

\paragraph{3D Point Error (3D PE).}
At each pixel $i$ with valid reference and predicted depth, we back-project the two depths into their respective target-camera frames. Let $U=\{i\in V:b_i=1\}$ and $\mathbf{u}_i=(u_i,v_i,1)^\top$ denote the homogeneous pixel coordinate. We use the reference intrinsics $K$ for the reference depth and the estimated render intrinsics $\hat K$ for the prediction. In metres,
\[
  \mathbf{x}_i=g_i K^{-1}\mathbf{u}_i,\qquad
  \hat{\mathbf{x}}_i=p_i\hat K^{-1}\mathbf{u}_i,\qquad
  \mathrm{3D~PE}=\frac{1}{|U|}\sum_{i\in U}\|\hat{\mathbf{x}}_i-\mathbf{x}_i\|_2 .
\]
This error measures the displacement of corresponding visible points and reflects both depth and camera calibration. We apply no scale or pose alignment. Both 3D metrics exclude surfaces hidden from the target view. We report coverage $|U|/|V|$ alongside them because missing predictions reduce the set of points evaluated.

\paragraph{Chamfer distance (CD).}
We sample up to 8,192 pixels from $U$ without replacement using a fixed seed of 2026. The same pixels define the reference and predicted point sets. For each point in one set, we measure the Euclidean distance to its nearest neighbour in the other. CD averages the two directional means in metres. Unlike 3D PE, CD allows a match at a different pixel.

\par\medskip
\noindent\begin{minipage}{\linewidth}
\centering
\captionsetup{hypcap=false}
\captionof{table}{\textbf{Visible-surface errors, depth coverage and PSNR.} We average scene values within each dataset, then weight the six datasets equally. Rows follow Figure~\ref{fig:main_reconstruction}. Bold marks the best unrounded value in each column.}
\label{tab:surface_quality}
\small
\setlength{\tabcolsep}{4pt}
\renewcommand{\arraystretch}{1.04}
\begin{tabular*}{\linewidth}{@{\extracolsep{\fill}}lrrrr@{}}
\toprule
Model [effort] & 3D PE (m) $\downarrow$ & CD (m) $\downarrow$ & Coverage (\%) $\uparrow$ & PSNR (dB) $\uparrow$ \\
\midrule
GPT-6.3 Astra [Max] & \textbf{1.155} & \textbf{0.373} & \textbf{99.94} & \textbf{17.94} \\
GPT-6 Astra [Max] & 2.067 & 0.715 & 99.80 & 15.80 \\
Claude Opus 5.5 [High] & 2.197 & 0.700 & 99.33 & 12.09 \\
Kimi K3.1 Pro [Max] & 2.179 & 0.698 & 99.77 & 13.93 \\
GPT-6 Astra [High] & 2.023 & 0.640 & 99.53 & 13.23 \\
HY4 [High] & 3.318 & 1.113 & 99.79 & 13.22 \\
Claude Opus 5 [High] & 2.824 & 0.912 & 99.30 & 10.89 \\
Qwen3.8 Flash [XHigh] & 2.547 & 0.818 & 99.81 & 13.79 \\
Qwen3.8 Max [High] & 2.252 & 0.700 & 99.46 & 11.11 \\
DeepSeek v4.1 Flash [High] & 2.781 & 0.871 & 99.65 & 12.70 \\
GLM-5.3 Flash [Max] & 3.196 & 1.002 & 99.33 & 11.00 \\
GPT-5.6 Sol [High] & 2.811 & 0.901 & 98.71 & 11.03 \\
\bottomrule
\end{tabular*}
\end{minipage}

\paragraph{Interpreting distance across scene scales.}
For a fixed fractional depth error, the displacement in metres grows with distance. Across the twelve configurations, mean 3D PE reaches 7.129\,m on nuScenes and 5.841\,m on KITTI, compared with 0.175\,m on GraspNet. The two driving datasets therefore account for much of the absolute error even with equal dataset weights. Table~\ref{tab:point_datasets} separates these scales. AbsRel and $\delta_1$ in Figure~\ref{fig:main_reconstruction} provide complementary measures of relative depth accuracy.

\par\medskip
\noindent\begin{minipage}{\linewidth}
\centering
\captionsetup{hypcap=false}
\captionof{table}{\textbf{3D Point Error by dataset} (metres, lower is better). Each entry averages 20 scenes. Bold marks the lowest error for each dataset. The last row averages the twelve configurations.}
\label{tab:point_datasets}
\footnotesize
\setlength{\tabcolsep}{3pt}
\renewcommand{\arraystretch}{1.06}
\begin{tabular*}{\linewidth}{@{\extracolsep{\fill}}lrrrrrr@{}}
\toprule
Model [effort] & KITTI & nuScenes & ScanNet & ScanNet++ & YCB-Video & GraspNet \\
\midrule
GPT-6.3 Astra [Max] & \textbf{2.157} & \textbf{4.322} & \textbf{0.150} & \textbf{0.161} & \textbf{0.119} & \textbf{0.022} \\
GPT-6 Astra [Max] & 4.008 & 7.172 & 0.324 & 0.455 & 0.247 & 0.198 \\
Claude Opus 5.5 [High] & 5.541 & 6.285 & 0.374 & 0.569 & 0.289 & 0.125 \\
Kimi K3.1 Pro [Max] & 4.811 & 6.697 & 0.448 & 0.502 & 0.455 & 0.161 \\
GPT-6 Astra [High] & 4.152 & 6.189 & 0.388 & 0.566 & 0.430 & 0.412 \\
HY4 [High] & 5.632 & 12.177 & 0.654 & 0.821 & 0.455 & 0.171 \\
Claude Opus 5 [High] & 8.651 & 6.671 & 0.366 & 0.701 & 0.427 & 0.127 \\
Qwen3.8 Flash [XHigh] & 5.698 & 7.783 & 0.480 & 0.676 & 0.529 & 0.118 \\
Qwen3.8 Max [High] & 5.543 & 6.095 & 0.503 & 0.767 & 0.496 & 0.108 \\
DeepSeek v4.1 Flash [High] & 7.095 & 7.633 & 0.520 & 0.777 & 0.527 & 0.135 \\
GLM-5.3 Flash [Max] & 9.876 & 7.242 & 0.487 & 0.743 & 0.623 & 0.202 \\
GPT-5.6 Sol [High] & 6.934 & 7.281 & 0.830 & 0.886 & 0.613 & 0.324 \\
\midrule
Mean across models & 5.841 & 7.129 & 0.460 & 0.635 & 0.434 & 0.175 \\
\bottomrule
\end{tabular*}
\end{minipage}

\clearpage
\section{Input Ablation: Dataset Gains and Generation Time}
\label{sec:appendix_input_ablation}

Tables~\ref{tab:supp_ablation_delta} and~\ref{tab:supp_ablation_gains} compare depth accuracy for GPT-6 Astra [High]. Across the six datasets, $\delta_1$ rises from 60.3\% with a single calibrated view to 71.3\% with narrow baselines and 75.5\% with wide baselines.

\par\medskip\noindent\begin{minipage}{\textwidth}\captionsetup{hypcap=false}
  \centering
  \captionof{table}{\textbf{Astra depth accuracy by dataset.} Values are $\delta_1$ (\%). Macro averages weight the six datasets equally. Blue/orange ranks higher/lower accuracy within each row; bold marks the best unrounded value.}
  \label{tab:supp_ablation_delta}
  \begingroup
  \footnotesize
  \setlength{\tabcolsep}{4pt}
  \renewcommand{\arraystretch}{1.00}
  \begin{tabularx}{\textwidth}{@{}lRRR@{}}
    \toprule
    \cellcolor{suppheader}Dataset & \cellcolor{suppgeometry}Calibrated single & \cellcolor{suppgeometry}Three views, narrow & \cellcolor{suppgeometry}Three views, wide \\
    \midrule
    KITTI & \cellcolor[HTML]{F4F1ED}78.1 & \cellcolor[HTML]{7686C7}\textbf{78.7} & \cellcolor[HTML]{ED7A28}77.4 \\
    nuScenes & \cellcolor[HTML]{F4F1ED}71.8 & \cellcolor[HTML]{ED7A28}69.7 & \cellcolor[HTML]{7686C7}\textbf{72.6} \\
    ScanNet & \cellcolor[HTML]{ED7A28}66.5 & \cellcolor[HTML]{7686C7}\textbf{74.7} & \cellcolor[HTML]{F4F1ED}71.8 \\
    ScanNet++ & \cellcolor[HTML]{ED7A28}68.2 & \cellcolor[HTML]{7686C7}\textbf{76.6} & \cellcolor[HTML]{F4F1ED}70.7 \\
    YCB-Video & \cellcolor[HTML]{ED7A28}71.2 & \cellcolor[HTML]{7686C7}\textbf{81.9} & \cellcolor[HTML]{F4F1ED}79.7 \\
    GraspNet & \cellcolor[HTML]{ED7A28}5.9 & \cellcolor[HTML]{F4F1ED}46.1 & \cellcolor[HTML]{7686C7}\textbf{81.0} \\
    \midrule
    Macro average & \cellcolor[HTML]{ED7A28}60.3 & \cellcolor[HTML]{F4F1ED}71.3 & \cellcolor[HTML]{7686C7}\textbf{75.5} \\
    \bottomrule
  \end{tabularx}
  \endgroup
\end{minipage}\par\medskip
\par\medskip\noindent\begin{minipage}{\textwidth}\captionsetup{hypcap=false}
  \centering
  \captionof{table}{\textbf{Paired changes in depth accuracy.} Differences and 95\% intervals are in percentage points. Each comparison uses matched target scenes and 10,000 bootstrap resamples, stratified by dataset for macro intervals. Single denotes calibrated single-view input. Differences are computed before rounding and may differ from subtracting the rounded entries in Table~\ref{tab:supp_ablation_delta}. Blue/orange shows positive/negative changes on a shared zero-centered scale.}
  \label{tab:supp_ablation_gains}
  \begingroup
  \footnotesize
  \setlength{\tabcolsep}{4pt}
  \renewcommand{\arraystretch}{1.00}
  \begin{tabularx}{\textwidth}{@{}lRRRRRR@{}}
    \toprule
    & \multicolumn{2}{c}{\cellcolor{suppgeometry}Narrow $-$ single} & \multicolumn{2}{c}{\cellcolor{suppgeometry}Wide $-$ single} & \multicolumn{2}{c}{\cellcolor{suppgeometry}Wide $-$ narrow} \\
    \cmidrule(lr){2-3}\cmidrule(lr){4-5}\cmidrule(lr){6-7}
    \cellcolor{suppheader}Dataset & \cellcolor{suppgeometry}$\Delta\delta_1$ & \cellcolor{suppgeometry}95\% CI & \cellcolor{suppgeometry}$\Delta\delta_1$ & \cellcolor{suppgeometry}95\% CI & \cellcolor{suppgeometry}$\Delta\delta_1$ & \cellcolor{suppgeometry}95\% CI \\
    \midrule
    KITTI & \cellcolor[HTML]{F3F0ED}$+0.6$ & \cellcolor{suppneutral}$[-2.7,\,4.2]$ & \cellcolor[HTML]{F4F0EB}$-0.7$ & \cellcolor{suppneutral}$[-4.6,\,3.0]$ & \cellcolor[HTML]{F4EFE9}$-1.4$ & \cellcolor{suppneutral}$[-5.4,\,2.4]$ \\
    nuScenes & \cellcolor[HTML]{F4EEE7}$-2.1$ & \cellcolor{suppneutral}$[-5.2,\,0.8]$ & \cellcolor[HTML]{F3F0ED}$+0.9$ & \cellcolor{suppneutral}$[-1.5,\,3.2]$ & \cellcolor[HTML]{EFEDEB}$+3.0$ & \cellcolor{suppneutral}$[0.5,\,5.5]$ \\
    ScanNet & \cellcolor[HTML]{E6E5E9}$+8.2$ & \cellcolor{suppneutral}$[-5.8,\,22.0]$ & \cellcolor[HTML]{EBE9EA}$+5.3$ & \cellcolor{suppneutral}$[-11.4,\,22.1]$ & \cellcolor[HTML]{F4ECE5}$-2.9$ & \cellcolor{suppneutral}$[-17.1,\,12.2]$ \\
    ScanNet++ & \cellcolor[HTML]{E6E5E9}$+8.4$ & \cellcolor{suppneutral}$[2.4,\,14.5]$ & \cellcolor[HTML]{F0EDEC}$+2.5$ & \cellcolor{suppneutral}$[-5.5,\,10.2]$ & \cellcolor[HTML]{F3E8DE}$-5.9$ & \cellcolor{suppneutral}$[-11.6,\,0.2]$ \\
    YCB-Video & \cellcolor[HTML]{E2E2E8}$+10.7$ & \cellcolor{suppneutral}$[0.7,\,22.8]$ & \cellcolor[HTML]{E6E5E9}$+8.5$ & \cellcolor{suppneutral}$[-2.3,\,20.6]$ & \cellcolor[HTML]{F4EEE7}$-2.2$ & \cellcolor{suppneutral}$[-10.0,\,5.3]$ \\
    GraspNet & \cellcolor[HTML]{B1B8D9}$+40.2$ & \cellcolor{suppneutral}$[27.4,\,52.8]$ & \cellcolor[HTML]{7686C7}$+75.1$ & \cellcolor{suppneutral}$[64.1,\,85.4]$ & \cellcolor[HTML]{B9BFDB}$+34.9$ & \cellcolor{suppneutral}$[23.3,\,46.4]$ \\
    \midrule
    Macro average & \cellcolor[HTML]{E2E1E7}$+11.0$ & \cellcolor{suppneutral}$[7.1,\,14.9]$ & \cellcolor[HTML]{DADBE5}$+15.3$ & \cellcolor{suppneutral}$[11.0,\,19.4]$ & \cellcolor[HTML]{EDEBEB}$+4.2$ & \cellcolor{suppneutral}$[0.7,\,7.9]$ \\
    \bottomrule
  \end{tabularx}
  \endgroup
\end{minipage}\par\medskip

The largest gains occur on GraspNet. On ScanNet++, $\delta_1$ reaches 76.6\% with narrow views and 70.7\% with wide views.

\par\medskip\noindent\begin{minipage}{\textwidth}\captionsetup{hypcap=false}
  \centering
  \captionof{table}{\textbf{Astra generation-time distributions.} Each row contains 120 scenes. IQR is the 25th--75th percentile. The uncalibrated row provides a reference for the three calibrated conditions.}
  \label{tab:supp_ablation_runtime}
  \begingroup
  \footnotesize
  \setlength{\tabcolsep}{4pt}
  \renewcommand{\arraystretch}{1.00}
  \begin{tabularx}{\textwidth}{@{}lRRRRRR@{}}
    \toprule
    & \multicolumn{2}{c}{\cellcolor{suppgeometry}Recorded tokens (K)} & \multicolumn{4}{c}{\cellcolor{suppappearance}Generation time (min)} \\
    \cmidrule(lr){2-3}\cmidrule(lr){4-7}
    \cellcolor{suppheader}Input condition & \cellcolor{suppheader}Mean & \cellcolor{suppheader}Median & \cellcolor{suppheader}Mean & \cellcolor{suppheader}Median & \cellcolor{suppheader}IQR & \cellcolor{suppheader}95th percentile \\
    \midrule
    Uncalibrated single & \cellcolor{suppneutral}64.6 & \cellcolor{suppneutral}42.1 & \cellcolor{suppneutral}7.1 & \cellcolor{suppneutral}5.4 & \cellcolor{suppneutral}3.7--10.8 & \cellcolor{suppneutral}13.8 \\
    \midrule
    Calibrated single & \cellcolor{suppneutral}52.3 & \cellcolor{suppneutral}48.3 & \cellcolor{suppneutral}12.5 & \cellcolor{suppneutral}5.8 & \cellcolor{suppneutral}4.8--7.3 & \cellcolor{suppneutral}10.3 \\
    Three views, narrow & \cellcolor{suppneutral}75.5 & \cellcolor{suppneutral}71.7 & \cellcolor{suppneutral}7.2 & \cellcolor{suppneutral}6.7 & \cellcolor{suppneutral}5.4--8.0 & \cellcolor{suppneutral}11.5 \\
    Three views, wide & \cellcolor{suppneutral}78.1 & \cellcolor{suppneutral}73.1 & \cellcolor{suppneutral}13.7 & \cellcolor{suppneutral}6.9 & \cellcolor{suppneutral}5.9--8.2 & \cellcolor{suppneutral}12.5 \\
    \bottomrule
  \end{tabularx}
  \endgroup
\end{minipage}\par\medskip

Median generation time increases from 5.8 minutes for a single calibrated view to 6.7 and 6.9 minutes for narrow and wide baselines, respectively (Table~\ref{tab:supp_ablation_runtime}). The means vary more widely, from 7.2 to 13.7 minutes.

\clearpage
\section{Sim2Sim2Sim: Task Outcomes and Reconstruction Quality}
\label{sec:appendix_sim2sim2sim}

\subsection{Task success}
Table~\ref{tab:supp_sim_tasks} reports end-to-end success on 15 tasks. Direct planning succeeds when the plan executes successfully in the original scene. For both reconstruction conditions and the Native GT Oracle, success requires planning acceptance and successful replay in the original scene.

\par\medskip\noindent\begin{minipage}{\textwidth}\captionsetup{hypcap=false}
\centering
\captionof{table}{\textbf{Task-level end-to-end success.} Each cell reports successes out of three planning trials. Orange-to-blue shading denotes increasing success; bold marks the best count per task, including ties.}
\label{tab:supp_sim_tasks}
\begingroup\footnotesize
\setlength{\tabcolsep}{4pt}
\renewcommand{\arraystretch}{1.14}
\begin{tabularx}{\textwidth}{l>{\raggedright\arraybackslash}Xcccc}
\toprule
    \cellcolor{suppheader}Domain & \cellcolor{suppheader}Task & \cellcolor{suppsemantic}\shortstack{RGB\\direct} & \cellcolor{suppsemantic}\shortstack{RGB\\reconstruction} & \cellcolor{suppsemantic}\shortstack{Depth-assisted\\reconstruction} & \cellcolor{suppsemantic}\shortstack{Native GT\\Oracle} \\
\midrule
    Tabletop & B1: Block stacking & \cellcolor[HTML]{ED7A28}0/3 & \cellcolor[HTML]{F2C9AB}1/3 & \cellcolor[HTML]{7686C7}\textbf{3/3} & \cellcolor[HTML]{7686C7}\textbf{3/3} \\
     & B2: Phone placement on a stand & \cellcolor[HTML]{ED7A28}0/3 & \cellcolor[HTML]{F2C9AB}1/3 & \cellcolor[HTML]{CACDE0}2/3 & \cellcolor[HTML]{7686C7}\textbf{3/3} \\
     & B3: Two cans into a box & \cellcolor[HTML]{CACDE0}2/3 & \cellcolor[HTML]{7686C7}\textbf{3/3} & \cellcolor[HTML]{CACDE0}2/3 & \cellcolor[HTML]{7686C7}\textbf{3/3} \\
     & B4: Bimanual handover & \cellcolor[HTML]{ED7A28}0/3 & \cellcolor[HTML]{ED7A28}0/3 & \cellcolor[HTML]{ED7A28}0/3 & \cellcolor[HTML]{CACDE0}\textbf{2/3} \\
     & B5: Mug hanging & \cellcolor[HTML]{ED7A28}0/3 & \cellcolor[HTML]{ED7A28}0/3 & \cellcolor[HTML]{ED7A28}0/3 & \cellcolor[HTML]{7686C7}\textbf{3/3} \\
\midrule
    Room & R1: Toaster (FloorPlan20) & \cellcolor[HTML]{ED7A28}0/3 & \cellcolor[HTML]{CACDE0}2/3 & \cellcolor[HTML]{7686C7}\textbf{3/3} & \cellcolor[HTML]{7686C7}\textbf{3/3} \\
     & R2: Desk lamp (FloorPlan224) & \cellcolor[HTML]{F2C9AB}1/3 & \cellcolor[HTML]{7686C7}\textbf{3/3} & \cellcolor[HTML]{7686C7}\textbf{3/3} & \cellcolor[HTML]{7686C7}\textbf{3/3} \\
     & R3: Desk lamp (FloorPlan327) & \cellcolor[HTML]{ED7A28}0/3 & \cellcolor[HTML]{ED7A28}0/3 & \cellcolor[HTML]{7686C7}\textbf{3/3} & \cellcolor[HTML]{7686C7}\textbf{3/3} \\
     & R4: Laptop (FloorPlan318) & \cellcolor[HTML]{7686C7}\textbf{3/3} & \cellcolor[HTML]{ED7A28}0/3 & \cellcolor[HTML]{ED7A28}0/3 & \cellcolor[HTML]{7686C7}\textbf{3/3} \\
     & R5: Statue (FloorPlan229) & \cellcolor[HTML]{ED7A28}0/3 & \cellcolor[HTML]{ED7A28}0/3 & \cellcolor[HTML]{ED7A28}0/3 & \cellcolor[HTML]{7686C7}\textbf{3/3} \\
\midrule
    Driving & CD1: Parked vehicle & \cellcolor[HTML]{CACDE0}2/3 & \cellcolor[HTML]{7686C7}\textbf{3/3} & \cellcolor[HTML]{7686C7}\textbf{3/3} & \cellcolor[HTML]{7686C7}\textbf{3/3} \\
     & CD2: Construction barriers & \cellcolor[HTML]{CACDE0}2/3 & \cellcolor[HTML]{7686C7}\textbf{3/3} & \cellcolor[HTML]{7686C7}\textbf{3/3} & \cellcolor[HTML]{7686C7}\textbf{3/3} \\
     & CD3: Accident vehicles & \cellcolor[HTML]{CACDE0}2/3 & \cellcolor[HTML]{ED7A28}0/3 & \cellcolor[HTML]{CACDE0}2/3 & \cellcolor[HTML]{7686C7}\textbf{3/3} \\
     & CD4: Leaving a parking space & \cellcolor[HTML]{CACDE0}2/3 & \cellcolor[HTML]{7686C7}\textbf{3/3} & \cellcolor[HTML]{7686C7}\textbf{3/3} & \cellcolor[HTML]{7686C7}\textbf{3/3} \\
     & CD5: Opening car door & \cellcolor[HTML]{7686C7}\textbf{3/3} & \cellcolor[HTML]{7686C7}\textbf{3/3} & \cellcolor[HTML]{7686C7}\textbf{3/3} & \cellcolor[HTML]{7686C7}\textbf{3/3} \\
\bottomrule
\end{tabularx}\endgroup
\par\smallskip
{\footnotesize\raggedright Room tasks require approaching the named object. Driving tasks require passing the event obstacle and stopping. All planning, compilation, search, and replay failures remain in the denominator.\par}
\end{minipage}\par\medskip

\paragraph{Planning and replay.}
Desk-lamp navigation (R3) illustrates the distinction. Both reconstruction conditions achieve three successful replays, but only the depth-assisted plans pass the planning checks. Their end-to-end scores are therefore 0/3 for RGB and 3/3 for depth-assisted reconstruction.

\paragraph{Geometry score.}
Table~\ref{tab:supp_sim_quality} reports $100G_d$ from Eq.~\eqref{eq:supp_components}, with each domain contributing five equally weighted scenes. Depth errors cover the observed views, including the inputs to the depth-assisted condition. Driving uses depths from 0.5 to 60\,m. The R3 scores include the window region excluded from the illustration in Figure~\ref{fig:sim2sim2sim}.

\clearpage
\subsection{Geometry quality and action success}
Depth assistance lowers mean AbsRel and RMSE in all three domains. The largest gain in end-to-end success occurs in room navigation (5/15 to 9/15). Tabletop manipulation and driving each gain two successes, rising from 5/15 to 7/15 and from 12/15 to 14/15, respectively.

\par\medskip\noindent\begin{minipage}{\textwidth}\captionsetup{hypcap=false}
\centering
\captionof{table}{\textbf{Reconstruction geometry and end-to-end success.} Geometry metrics average five scenes per domain; success rates use 15 planning trials per condition. Blue/orange marks better/worse ranks within each domain and metric; bold marks the best unrounded value.}
\label{tab:supp_sim_quality}
\begingroup\footnotesize
\setlength{\tabcolsep}{4pt}
\renewcommand{\arraystretch}{1.14}
\begin{tabularx}{\textwidth}{lRRRR>{\centering\arraybackslash}p{1.02in}}
\toprule
    \cellcolor{suppheader}Condition & \cellcolor{suppgeometry}AbsRel $\downarrow$ & \cellcolor{suppgeometry}\shortstack{RMSE $\downarrow$\\(m)} & \cellcolor{suppgeometry}$\delta_1$ $\uparrow$ (\%) & \cellcolor{suppoverall}\shortstack{Geometry\\Score $\uparrow$} & \cellcolor{suppsemantic}Success $\uparrow$ \\
\midrule
\multicolumn{6}{l}{\textbf{Tabletop} (five scenes)} \\
    RGB direct planning & \cellcolor{suppneutral}--- & \cellcolor{suppneutral}--- & \cellcolor{suppneutral}--- & \cellcolor{suppneutral}--- & \cellcolor[HTML]{ED7A28}2/15 (13.3\%) \\
    RGB reconstruction & \cellcolor[HTML]{ED7A28}0.17407 & \cellcolor[HTML]{ED7A28}0.44913 & \cellcolor[HTML]{ED7A28}85.12 & \cellcolor[HTML]{ED7A28}85.15 & \cellcolor[HTML]{F2C9AB}5/15 (33.3\%) \\
    Depth-assisted reconstruction & \cellcolor[HTML]{7686C7}\textbf{0.00199} & \cellcolor[HTML]{7686C7}\textbf{0.01816} & \cellcolor[HTML]{7686C7}\textbf{99.94} & \cellcolor[HTML]{7686C7}\textbf{99.87} & \cellcolor[HTML]{CACDE0}7/15 (46.7\%) \\
    Native GT Oracle & \cellcolor{suppneutral}--- & \cellcolor{suppneutral}--- & \cellcolor{suppneutral}--- & \cellcolor{suppneutral}--- & \cellcolor[HTML]{7686C7}\textbf{14/15 (93.3\%)} \\
\midrule
\multicolumn{6}{l}{\textbf{Room} (five scenes)} \\
    RGB direct planning & \cellcolor{suppneutral}--- & \cellcolor{suppneutral}--- & \cellcolor{suppneutral}--- & \cellcolor{suppneutral}--- & \cellcolor[HTML]{ED7A28}4/15 (26.7\%) \\
    RGB reconstruction & \cellcolor[HTML]{ED7A28}0.09310 & \cellcolor[HTML]{ED7A28}0.25958 & \cellcolor[HTML]{ED7A28}85.38 & \cellcolor[HTML]{ED7A28}88.43 & \cellcolor[HTML]{F2C9AB}5/15 (33.3\%) \\
    Depth-assisted reconstruction & \cellcolor[HTML]{7686C7}\textbf{0.02688} & \cellcolor[HTML]{7686C7}\textbf{0.24590} & \cellcolor[HTML]{7686C7}\textbf{97.34} & \cellcolor[HTML]{7686C7}\textbf{97.36} & \cellcolor[HTML]{CACDE0}9/15 (60.0\%) \\
    Native GT Oracle & \cellcolor{suppneutral}--- & \cellcolor{suppneutral}--- & \cellcolor{suppneutral}--- & \cellcolor{suppneutral}--- & \cellcolor[HTML]{7686C7}\textbf{15/15 (100.0\%)} \\
\midrule
\multicolumn{6}{l}{\textbf{Driving} (five scenes)} \\
    RGB direct planning & \cellcolor{suppneutral}--- & \cellcolor{suppneutral}--- & \cellcolor{suppneutral}--- & \cellcolor{suppneutral}--- & \cellcolor[HTML]{ED7A28}11/15 (73.3\%) \\
    RGB reconstruction & \cellcolor[HTML]{ED7A28}0.13882 & \cellcolor[HTML]{ED7A28}7.55153 & \cellcolor[HTML]{ED7A28}84.55 & \cellcolor[HTML]{ED7A28}86.18 & \cellcolor[HTML]{F2C9AB}12/15 (80.0\%) \\
    Depth-assisted reconstruction & \cellcolor[HTML]{7686C7}\textbf{0.07038} & \cellcolor[HTML]{7686C7}\textbf{5.92098} & \cellcolor[HTML]{7686C7}\textbf{92.75} & \cellcolor[HTML]{7686C7}\textbf{93.09} & \cellcolor[HTML]{CACDE0}14/15 (93.3\%) \\
    Native GT Oracle & \cellcolor{suppneutral}--- & \cellcolor{suppneutral}--- & \cellcolor{suppneutral}--- & \cellcolor{suppneutral}--- & \cellcolor[HTML]{7686C7}\textbf{15/15 (100.0\%)} \\
\bottomrule
\end{tabularx}\endgroup
\par\smallskip
{\footnotesize\raggedright Direct planning produces no reconstructed geometry. Native GT Oracle uses original geometry and physics without reconstruction; reconstruction metrics are therefore not applicable.\par}
\end{minipage}\par\medskip

\section{Real2Sim2Real: Resource Accounting and Videos}
\label{sec:appendix_real2sim2real}

\paragraph{Task outcomes.}
In the pouring task, fixed replay completed the pour and returned the cylinder. Neither online trial completed the pour.

\paragraph{Recorded usage.}
Reconstruction and exploration accounted for 95,639 and 12,284 recorded tokens for the orange, 160,514 and 12,587 for the two fruits, and 249,026 and 57,691 for pouring. One orange-task call has no recorded token count.

\paragraph{Companion videos.}
The project website provides 30-second versions of the three fixed replays:
\href{https://spatial-coding-exam-english.braveeagle262144.chatgpt.site/media/V1_orange.mp4}{V1 (orange)},
\href{https://spatial-coding-exam-english.braveeagle262144.chatgpt.site/media/V2_orange_apple.mp4}{V2 (two fruits)}, and
\href{https://spatial-coding-exam-english.braveeagle262144.chatgpt.site/media/V3_liquid_pouring.mp4}{V3 (pouring)}.
The supplementary package contains 40-second versions.

\clearpage
\section{Additional Visualizations}
\label{sec:appendix_more_visualization}

Figures~\ref{fig:supp_visual_tabletop}--\ref{fig:supp_visual_nuscenes} compare twelve VLM configurations, including GPT-6 Astra at High and Max effort and GPT-6.3 Astra at Max effort, using one uncalibrated RGB image from each dataset. Each scene's depth color scale is capped at the 98th percentile of valid reference depth for visualization only; semantic maps share the dataset palette. Panels report LPIPS ($\downarrow$), AbsRel ($\downarrow$), and mIoU ($\uparrow$, \%).

\begin{center}
\begin{minipage}{\textwidth}
  \captionsetup{hypcap=false,skip=4pt}
  \centering
  \includegraphics[width=\linewidth,height=7.55in,keepaspectratio]{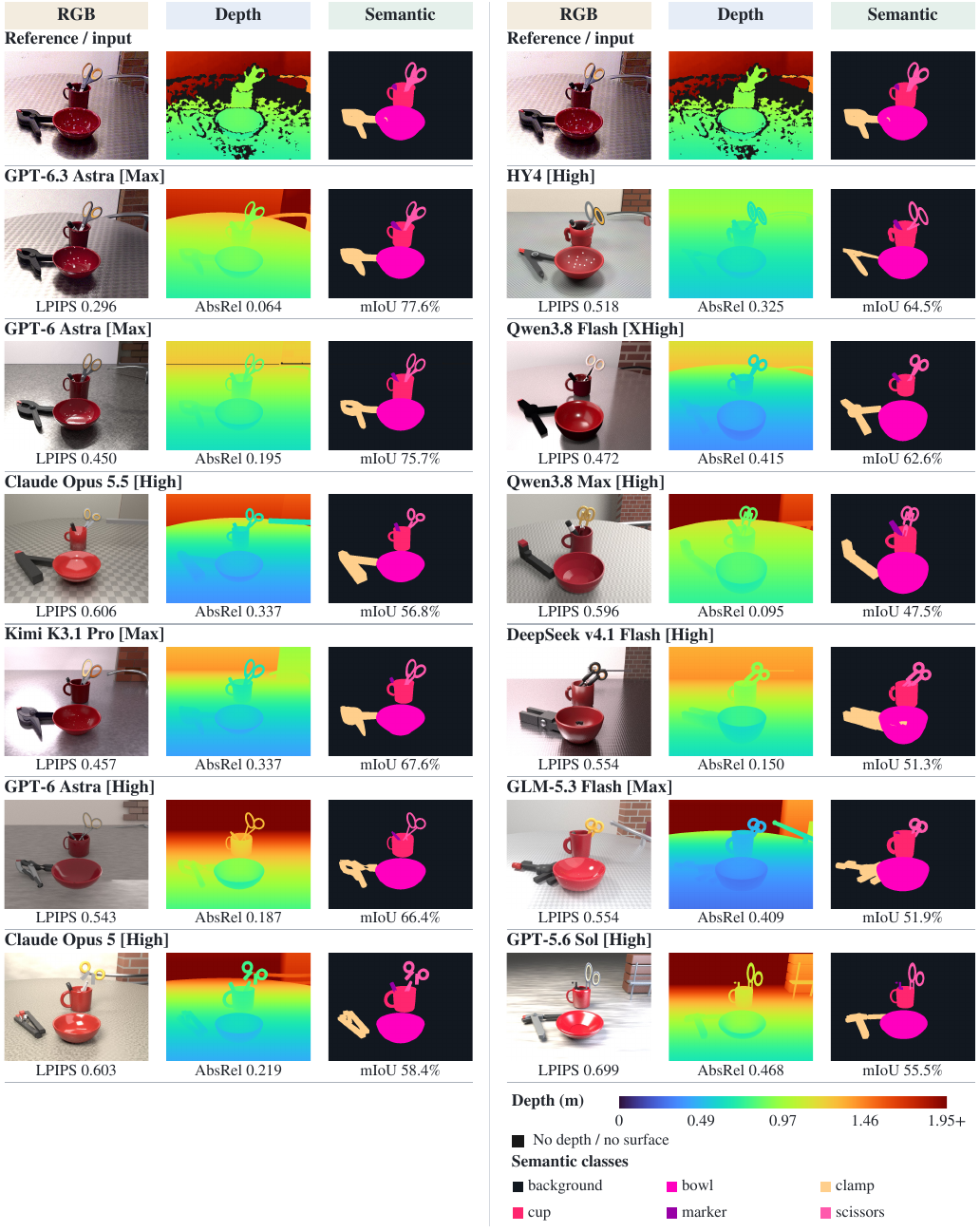}\captionof{figure}{\textbf{Tabletop reconstruction on YCB-Video} (scene \texttt{ycb\_0027}, frame 000673). Reference rows repeat the input RGB and evaluation annotations for both model groups.}
  \label{fig:supp_visual_tabletop}
\end{minipage}
\end{center}

\clearpage
\begin{center}
\begin{minipage}{\textwidth}
  \captionsetup{hypcap=false,skip=4pt}
  \centering
  \includegraphics[width=\linewidth,height=8.63in,keepaspectratio]{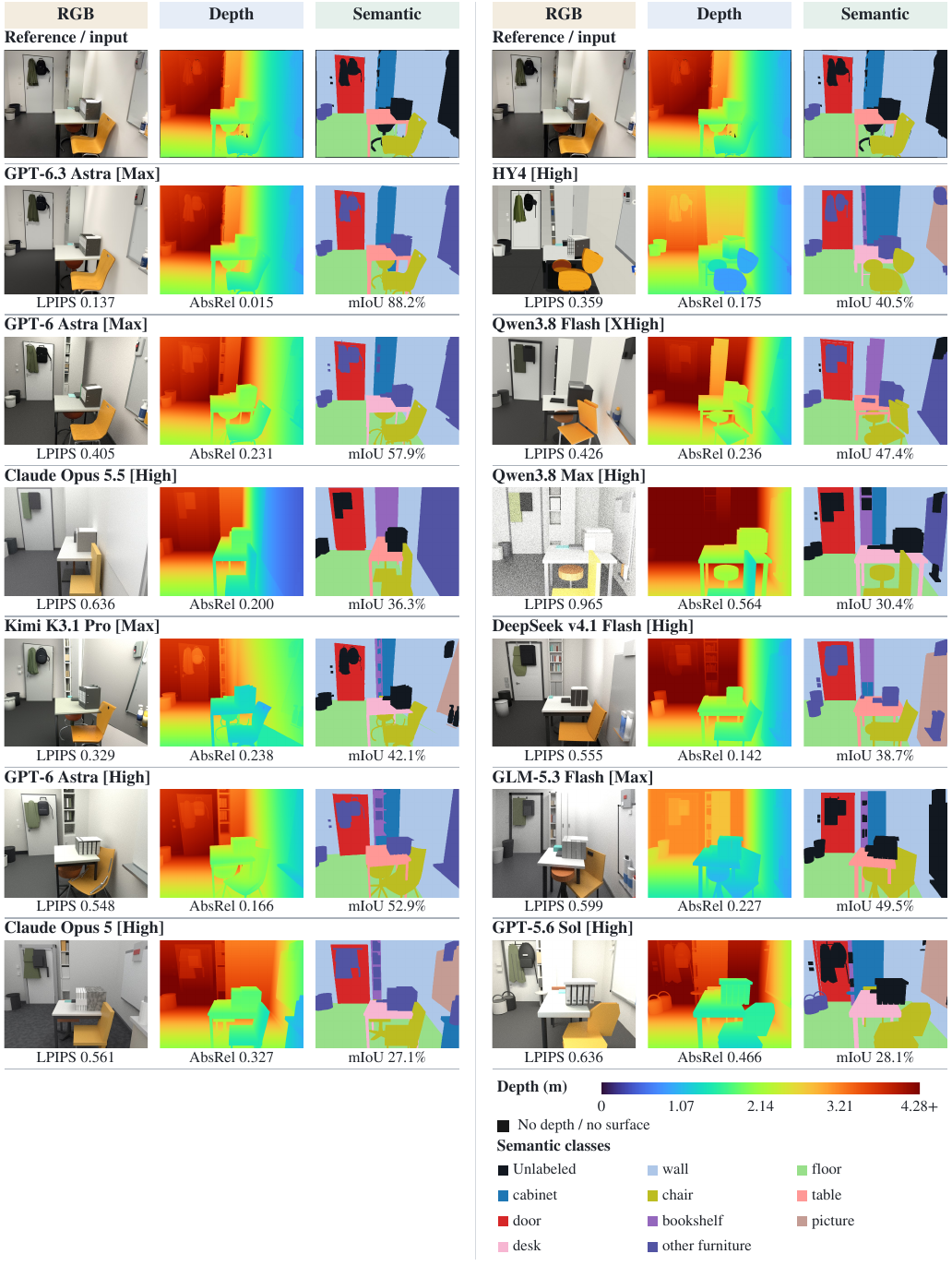}\captionof{figure}{\textbf{Indoor reconstruction on ScanNet++} (scene \texttt{238b940049}, frame 5770). RGB, depth, and semantic renderings use the target view; the reference row is repeated for both model groups.}
  \label{fig:supp_visual_indoor}
\end{minipage}
\end{center}

\clearpage
\begin{center}
\begin{minipage}{\textwidth}
  \captionsetup{hypcap=false,skip=4pt}
  \centering
  \includegraphics[width=\linewidth,height=8.63in,keepaspectratio]{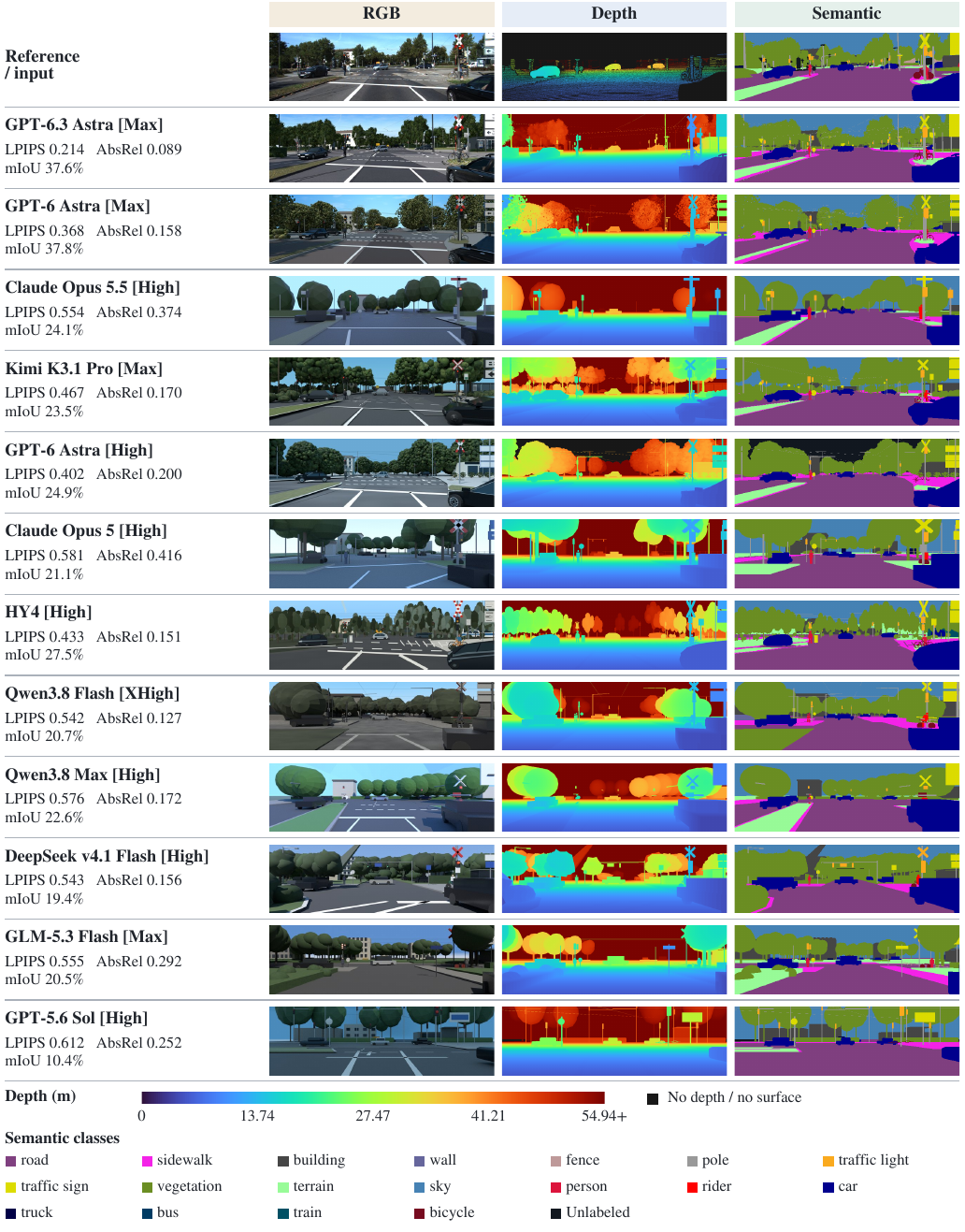}\captionof{figure}{\textbf{Driving-scene reconstruction on KITTI 2015} (scene \texttt{000013}, frame 0000000111). The wide target images are preserved. Dark regions in reference depth indicate unavailable measurements.}
  \label{fig:supp_visual_driving}
\end{minipage}
\end{center}

\clearpage
\begin{center}
\begin{minipage}{\textwidth}
  \captionsetup{hypcap=false,skip=4pt}
  \centering
  \includegraphics[width=\linewidth,height=8.63in,keepaspectratio]{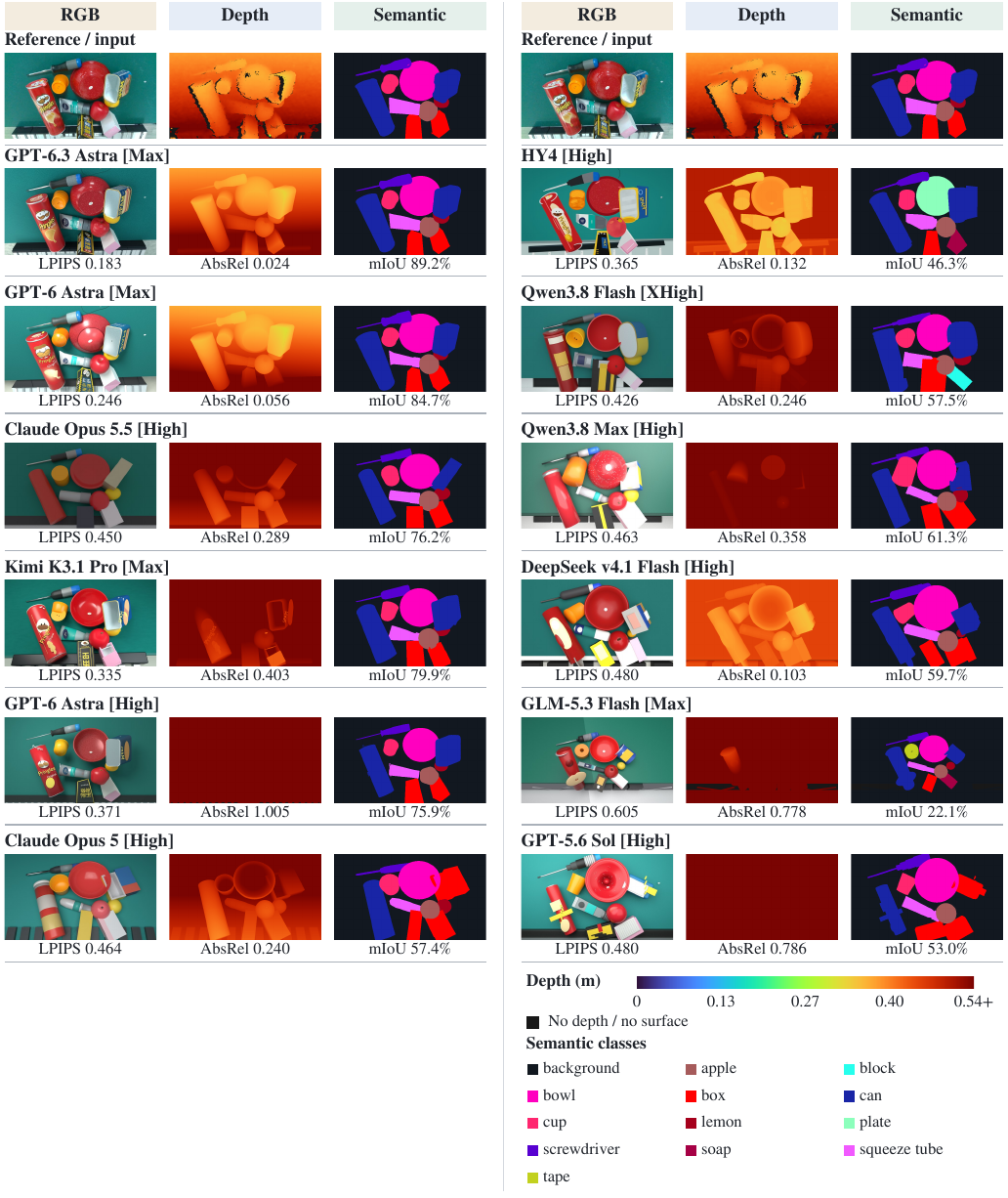}\captionof{figure}{\textbf{Tabletop reconstruction on GraspNet} (scene \texttt{graspnet\_scene\_0135}, frame 0128). Both model groups include the same reference RGB, depth, and semantic images.}
  \label{fig:supp_visual_graspnet}
\end{minipage}
\end{center}

\clearpage
\begin{center}
\begin{minipage}{\textwidth}
  \captionsetup{hypcap=false,skip=4pt}
  \centering
  \includegraphics[width=\linewidth,height=8.63in,keepaspectratio]{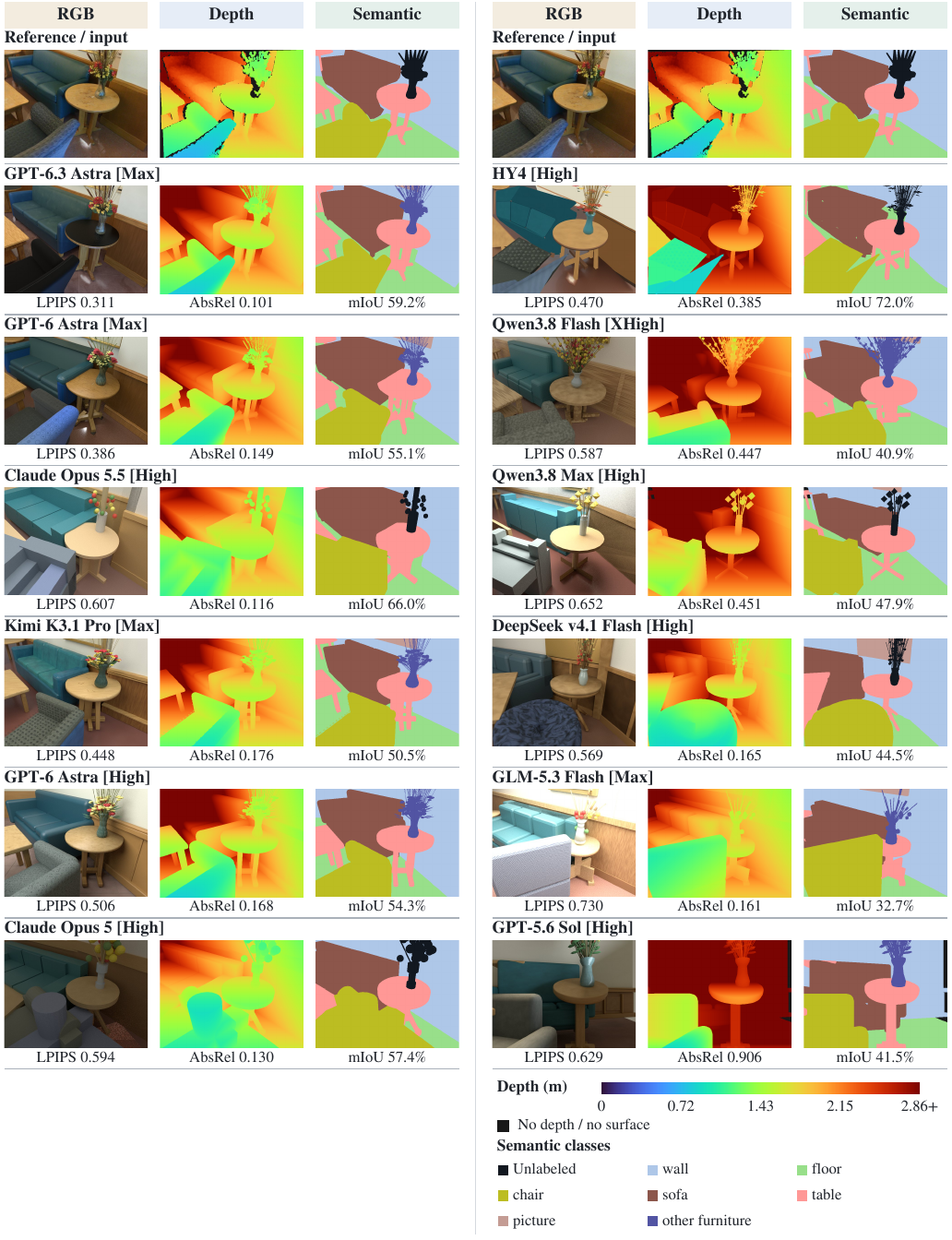}\captionof{figure}{\textbf{Indoor reconstruction on ScanNet} (scene \texttt{scene0549\_00}, frame 00042). Reference rows repeat the input RGB and evaluation annotations for both model groups.}
  \label{fig:supp_visual_scannet}
\end{minipage}
\end{center}

\clearpage
\begin{center}
\begin{minipage}{\textwidth}
  \captionsetup{hypcap=false,skip=4pt}
  \centering
  \includegraphics[width=\linewidth,height=8.63in,keepaspectratio]{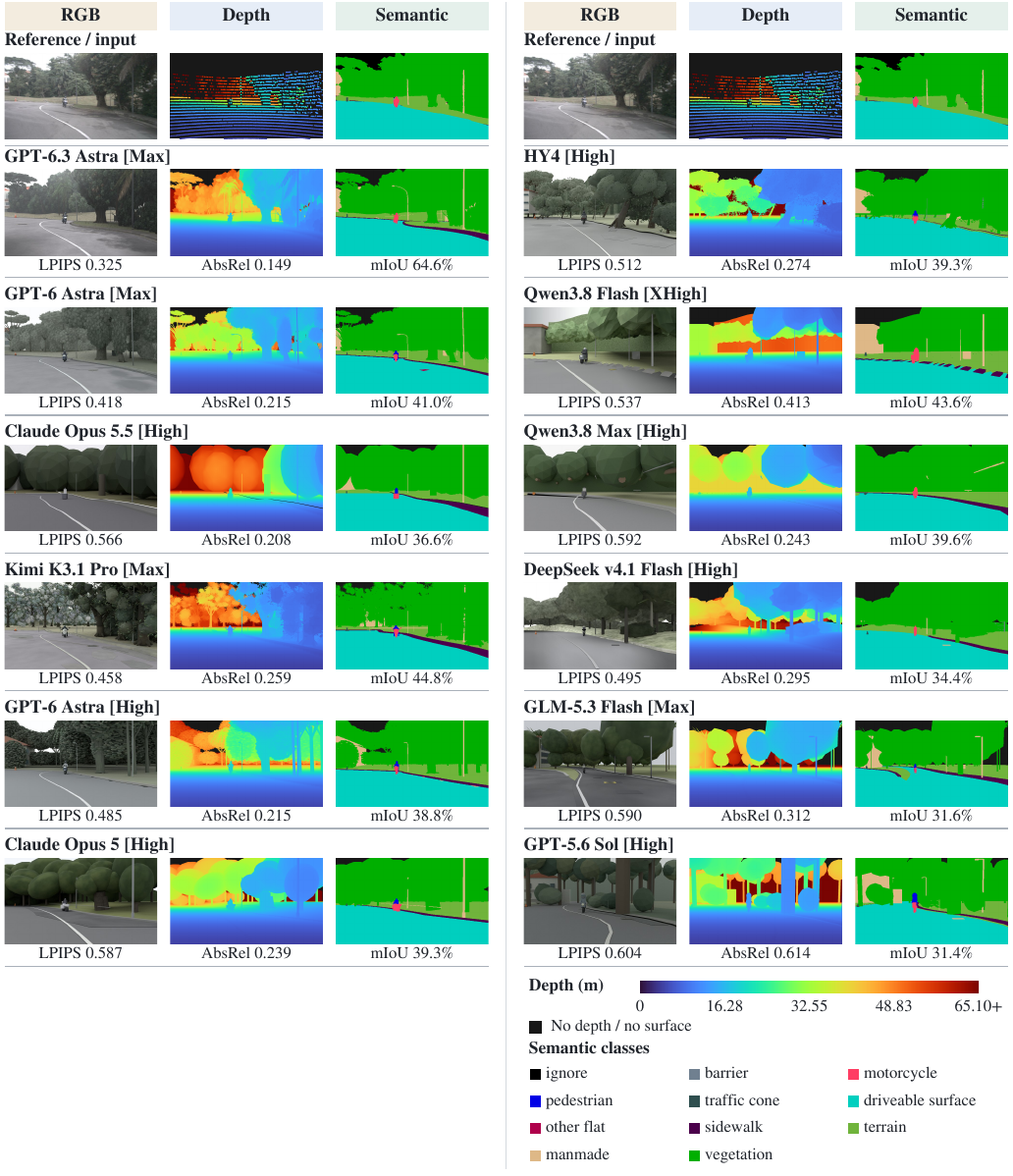}\captionsetup{justification=raggedright,singlelinecheck=false}
  \captionof{figure}{\textbf{Driving-scene reconstruction on nuScenes}. Reference depth shows measured LiDAR samples with enlarged markers and the shared metric color scale; missing regions remain unfilled.\newline
  Scene \texttt{scene-0919}; frame token \texttt{09a20583399143658e41d35c671b0939}.}
  \label{fig:supp_visual_nuscenes}
\end{minipage}
\end{center}

\clearpage
\section{VLM Prompt Examples}
\label{sec:appendix_prompt_examples}
We reproduce the shared instructions and three GPT-6 Astra [High] task prompts, each with one uncalibrated RGB image. Only the opening role sentence is shortened and metadata layout reformatted; other content is preserved. Here, ``ONLY \texttt{input/task.json}'' refers to externally supplied task metadata. For uncalibrated tasks, preview and final rendering additionally use \texttt{camera\_estimate.json}, which is generated by the model during reconstruction.

\begin{suppprompt}[9.5]{System prompt (shared across the three examples)}
You are a scene reconstruction agent. Reconstruct the supplied RGB view(s) as one metric Blender scene. In your first response, use the shell tool to write a complete build_scene.py and run Blender to build and save the scene. Combine file writing and execution in one command. Do not merely list files or propose a plan. If execution feedback and renders are provided, inspect them and execute any necessary revision. Finish when satisfied.

Use only input/task.json, the supplied input/view_N images and your own generated artifacts. Do not access other tasks, external services, downloads, pretrained perception, package installation, ground truth, credentials, or previous experiment results. The target view is index 0. Only the attached views are allowed.

Create arbitrary Blender meshes, procedural geometry, colors, materials and lights with bpy. Geometry coordinates MUST be the target RGB optical camera coordinates: metres, x right, y down, z forward. World geometry, not the evaluation camera, must encode the scene orientation and layout. Camera transforms in input are camera-to-target. Infer metric size from image evidence and allowed calibration. Do not paste the input image onto a plane or use it as a texture. Purely procedural material nodes are allowed. Geometry must be opaque mesh surfaces; no transparency, volumes, hair, or external assets.

Follow dataset_context in input/task.json for the dataset's scene description, label meanings and ignore/background IDs. Set obj['semantic_id'] to an integer from the complete class list in input/task.json for every visible mesh (or its parent). ID 0 has a dataset-specific meaning; do not assume it always means unlabelled. Do not assign categories by display colors; model materials should reproduce the RGB appearance. Start build_scene.py from an empty scene with bpy.ops.wm.read_factory_settings(use_empty=True). Define your geometry and lighting directly; this is not limited to a fixed primitive API.

Finish build_scene.py with:
import sys
sys.path.insert(0, '/opt/awsm')
from bridge import finish
finish()

The provided finish() validates semantic IDs, renders checks/view_0.png (and the selected auxiliary views when available), and saves scene.blend, cameras.json and build_complete.json. It reads ONLY input/task.json. Do not modify the bridge. It fixes preview camera poses, 8 Cycles CPU samples, 2 threads, Standard color, and preview width about 640 px. Preserve all supplied calibration.

For a task WITHOUT K_rgb: estimate a plausible pinhole intrinsic matrix for the ORIGINAL RGB resolution and write camera_estimate.json as {"K_rgb": [[fx,0,cx],[0,fy,cy],[0,0,1]]}. You may revise this estimate together with the scene; rebuild after each change. The bridge uses this estimate for previews, and the final successful build's estimate is also used for final RGB, metric z-depth and semantic rendering, with the appropriate output pixel-grid conversion. Hidden true calibration is never supplied to you or substituted for your estimated RGB camera in final rendering. The target camera remains at the origin with the optical axes above. For tasks WITH K_rgb, preserve and use the supplied matrices for both previews and final rendering; no camera_estimate.json is needed.

Execute:
/opt/blender/blender --background --factory-startup --threads 2 --python-exit-code 1 --python build_scene.py

Prefer efficient mesh creation rather than thousands of slow operators. Shell commands have a 240 second timeout; all previews for a build share it. If you receive an execution error, repair and execute the code. Any subsequent feedback includes updated selected-view previews; the original RGB images remain in context. Every revision must execute and save a complete scene, rather than only propose changes. The last successful build is retained. Final evaluation is offline and is never returned to you.
\end{suppprompt}
\clearpage

\subsection{Driving example: nuScenes}
\label{sec:prompt_driving}
Scene \texttt{scene-0919}; target RGB shown in Figure~\ref{fig:supp_visual_nuscenes}.
\begin{suppprompt}{Driving task metadata (nuScenes)}
dataset: nuScenes benchmark20 nuscenes16 v1
domain: driving
version: dataset-context-v1
coordinate_system: OpenCV target camera coordinates; metres
views: [{"index": 0, "target": true, "image_size": [1600, 900]}]

description:
Reconstruct the visible driving scene: road surfaces, surrounding structures and traffic participants observed in the target image.

label_rules:
Use the supplied nuScenes 16-class semantic IDs 1 through 16. ID 0 is ignore/unlabelled, not road. Use ID 11 for driveable_surface and appropriate supplied semantic IDs for identifiable geometry.
ignore_ids: [0]; background_ids: []

classes (id: name):
0: ignore; 1: barrier; 2: bicycle; 3: bus; 4: car; 5: construction_vehicle; 6: motorcycle;
7: pedestrian; 8: traffic_cone; 9: trailer; 10: truck; 11: driveable_surface; 12: other_flat;
13: sidewalk; 14: terrain; 15: manmade; 16: vegetation

View 0 TARGET
\end{suppprompt}

\subsection{Room example: ScanNet++}
\label{sec:prompt_room}
Scene \texttt{238b940049}; target RGB shown in Figure~\ref{fig:supp_visual_indoor}.
\begin{suppprompt}{Room task metadata (ScanNet++)}
dataset: ScanNet++ benchmark20 scannet20 v1
domain: room
version: dataset-context-v1
coordinate_system: OpenCV target camera coordinates; metres
views: [{"index": 0, "target": true, "image_size": [960, 720]}]

description:
Reconstruct the visible indoor scene: room surfaces, furniture and other objects observed in the target image.

label_rules:
Use the supplied ScanNet continuous IDs 1 through 20. ID 0 is unlabelled/ignore, not a floor or wall class; use the appropriate semantic class for identifiable geometry.
ignore_ids: [0]; background_ids: []

classes (id: name):
0: unlabeled; 1: wall; 2: floor; 3: cabinet; 4: bed; 5: chair; 6: sofa; 7: table; 8: door;
9: window; 10: bookshelf; 11: picture; 12: counter; 13: desk; 14: curtain; 15: refrigerator;
16: shower curtain; 17: toilet; 18: sink; 19: bathtub; 20: other furniture

View 0 TARGET
\end{suppprompt}
\clearpage

\subsection{Tabletop example: YCB-Video}
\label{sec:prompt_tabletop}
Scene \texttt{ycb\_0027}; target RGB shown in Figure~\ref{fig:supp_visual_tabletop}.
\begin{suppprompt}{Tabletop task metadata (YCB-Video)}
dataset: YCB tabletop20 shared semantic v1
domain: tabletop
version: tabletop-shared-semantic-v1
coordinate_system: OpenCV target camera coordinates; metres
views: [{"index": 0, "target": true, "image_size": [640, 480]}]

description:
Reconstruct the visible tabletop scene: objects, supporting surfaces and surrounding background observed in the target image.

label_rules:
Use the supplied shared semantic class IDs 0 through 47 for both YCB and GraspNet. These are semantic categories, not original dataset object identities. ID 0 is evaluated background, including the table and other non-target surfaces. There is no separate table class. ID 255 is ignore/unlabelled. Infer object geometry from the supplied images rather than loading object assets.
ignore_ids: [255]; background_ids: [0]

classes (id: name):
0: background; 1: apple; 2: ball; 3: banana; 4: block; 5: bolt; 6: bottle; 7: bowl; 8: box;
9: camel; 10: can; 11: cap; 12: clamp; 13: cup; 14: deer; 15: dragon; 16: drill; 17: elephant;
18: giraffe; 19: gorilla; 20: hippopotamus; 21: knife; 22: lemon; 23: lion; 24: marker;
25: mechanical_component; 26: monkey; 27: mouse; 28: orange; 29: padlock; 30: peach; 31: pear;
32: peeler; 33: pitcher; 34: plate; 35: plum; 36: propeller; 37: puzzle_cube; 38: rhinoceros;
39: scissors; 40: screwdriver; 41: soap; 42: squeeze_tube; 43: strawberry; 44: tape; 45: tray;
46: vase; 47: zebra

View 0 TARGET
\end{suppprompt}

\clearpage
\section{Benchmark Construction and Annotation Protocol}
\label{sec:benchmark_construction}

\paragraph{Scenes and views.}
We selected 20 targets from each of six datasets, yielding 40 examples per domain. Each three-view input consists of the target and two of the four stored auxiliary views. The narrow and wide pairs share one auxiliary view in KITTI. Table~\ref{tab:construction_selection} summarizes how we selected scenes and how far the auxiliary cameras were from the target.

\par\medskip\noindent\begin{minipage}{\linewidth}
\centering\captionsetup{hypcap=false}
\captionof{table}{\textbf{Scene selection and camera baselines.} For each target, we average the distances from its camera center to the two auxiliary camera centers in each group. Narrow and wide columns report the median across the 20 targets, in metres.}
\label{tab:construction_selection}
\small\renewcommand{\arraystretch}{1.15}
\begin{tabularx}{\linewidth}{@{}lXrr@{}}
\toprule
Dataset & Scene selection & Narrow & Wide \\
\midrule
KITTI 2015 & Labeled training examples with KITTI Raw poses and moderate camera motion, limiting repeated selections from one drive. & 0.706 & 1.416 \\
nuScenes & Front-camera validation sequences with sufficient motion and view separation. & 0.872 & 1.995 \\
ScanNet & Distinct validation rooms with local RGB-D trajectories, excluding rooms used during development. & 0.153 & 0.345 \\
ScanNet++ & Posed iPhone views selected for furniture diversity, depth variation, and projected mesh and label coverage. & 0.155 & 0.415 \\
YCB-Video & Sequences spanning different supports and occlusions, together covering all 21 source object identities. & 0.044 & 0.087 \\
GraspNet & RealSense arrangements screened for visibility, sharpness, and valid depth across the seen, similar, and novel test splits. & 0.059 & 0.177 \\
\bottomrule
\end{tabularx}\end{minipage}\par\smallskip

The per-scene manifests list the frame IDs and camera poses for each input condition.

\paragraph{Metric depth.}
We score camera-axis depth in metres on each source's valid pixels. KITTI depth comes from calibrated stereo disparity. For nuScenes, we project one LiDAR sweep into the target camera and retain the nearest return per pixel. ScanNet retains its native depth grid and depth-to-color calibration. ScanNet++ depth comes from ray-casting the scan mesh into the undistorted target view. YCB-Video and GraspNet use sensor depth converted with the source depth factors.

\paragraph{Semantic references.}
For KITTI 2015, we used the official 19-class semantic annotations. For nuScenes, ScanNet, and ScanNet++, we used AI-assisted annotation. Human reviewers checked and approved the final mask for each of the 60 targets across these three datasets. For the two tabletop datasets, YCB-Video and GraspNet, we defined a shared vocabulary of 47 object categories plus background. We mapped each dataset's original object labels to these categories while preserving the original mask boundaries.

\end{document}